\PassOptionsToPackage{dvipsnames}{xcolor}
\documentclass{fairmeta}
\usepackage{textcomp}
\usepackage{amsmath,amssymb}
\usepackage{xspace}
\usepackage[shortlabels,inline]{enumitem}
\setcitestyle{numbers,square,comma}
\usepackage{adjustbox}
\graphicspath{{figures/}}

\providecommand{\Description}[1]{}

\newcommand{\compacttable}{%
  \small
  \renewcommand{\arraystretch}{0.95}%
  \setlength{\aboverulesep}{0.25ex}%
  \setlength{\belowrulesep}{0.4ex}%
  \setlength{\cmidrulesep}{0.3ex}%
  \captionsetup{skip=4pt}%
}

\title{FOCUS: Fixation from Omnidirectional Capture of Unconstrained Subjects}
\author{Moneish Kumar}
\author{Andrew Saba}
\author{Angelina Mitchell}
\author{Casey Fitzgerald}
\author{Claire McLean}
\author{Makenzie Meendering}
\author{Tristan Neil Rowdy Swartz}
\author{Miles Levrio}
\author{Jacob Sandakly}
\author{Steven Krenn}
\author{Vasu Agrawal}
\author{Michael Zollhoefer}
\affiliation{Meta Reality Labs}
\abstract{%
  {
  \centering
  \includegraphics[width=\linewidth,height=0.30\textheight,keepaspectratio]{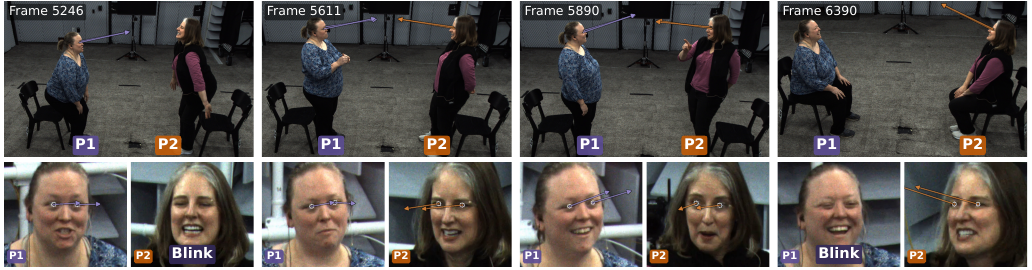}
  \captionsetup{hypcap=false}
  \captionof{figure}{\textbf{Gaze recovered from a natural conversation.} Kappa is fitted on
  each person's target-free solo segment from the same session. Top: per-eye
  FOCUS rays, colored by person, in a dome without gaze targets or
  eye-tracking hardware. Bottom: simultaneous close-ups with projected iris
  borders (white rings) and centers (dots). Blinks are detected from eyelid keypoints.}
  \captionsetup{hypcap=true}
  \label{fig:teaser}\par
}
\medskip

  Many high-fidelity multi-view datasets of people have been recorded for 3D
reconstruction, avatars, and motion research. Their cameras resolve the eyes
in detail, but the datasets lack gaze labels. We present FOCUS, a multi-view gaze
estimation method that needs no target-based calibration of the recorded
subject, which makes it possible to annotate such corpora with gaze after
capture. Modern iris detectors are accurate enough that triangulated iris
keypoints already approximate each eye's optical axis. To calibrate this
estimate, FOCUS uses fixation anchors: known 3D points such as
camera centers or points on calibrated surfaces.
Assuming that enough stable fixations, in different directions, land near
anchors, FOCUS softly matches each fixation to a nearby anchor without
knowing which one was fixated, and fits an effective offset between the
optical and visual axes of each subject, together with a 3D fixation point
for each retained group. A
learned refinement model, pretrained on eye-tracker recordings from VR
headsets and fine-tuned on $36$ labeled AVA-256 training subjects, then refines these
noisy, detection-based rays, with larger angular-error reductions at
higher head-relative gaze eccentricities. On eligible reference frames
with shared output support across three capture rigs, FOCUS achieves the
lowest measured mean angular error among the evaluated geometric and
pretrained appearance-based baselines. By combining calibrated geometry with learned refinement,
FOCUS makes existing multi-view recordings a practical source of per-eye
3D gaze annotations.

}

\begin{document}

\maketitle

\section{Introduction}
\label{sec:intro}

Where a person looks reveals what they attend to. Gaze indicates which
object a reach is directed toward~\cite{johansson2001eyehand,land2001everyday},
which participant a listener is following~\cite{vertegaal2001gaze}, and when a
speaker is approaching a turn transition~\cite{kendon1967gaze,
kendrick2023turntaking}. It also drives computational systems directly, from
audio- and gaze-conditioned avatar animation~\cite{richard2021audiogaze} to
the eye models that make synthesized faces convincing~\cite{schwartz2020eyes}.

Many multi-camera datasets of people have been recorded for geometry,
expression, and motion~\cite{joo2015panoptic,kirschstein2023nersemble,
pan2023renderme360,wuu2022multiface}. Their calibrated views
often resolve the iris clearly, yet they carry no gaze labels and no
calibration sequence, because gaze was never the goal. Without gaze labels,
supervised appearance-based estimators~\cite{cheng2024appearance} cannot be
trained or fine-tuned on them, off-the-shelf models transfer poorly to these
distant multi-view captures (Sec.~\ref{sec:exp:crossdataset}), and
conventional calibration cannot be applied after the fact. The iris
border, however, is directly visible in the image. Annotating it requires no
gaze knowledge, which is why eye landmarks have been labeled at
scale~\cite{ablavatski2020iris,garbin2019openeds,fuhl2021teyed} and why
modern detectors localize them reliably. Finding the iris in a 2D image is a
far easier problem than inferring a 3D gaze direction from appearance, and
once the iris is found in several calibrated views, the rig's own calibration
supplies the 3D. Triangulated iris keypoints yield metric eye positions and
optical axes that already approximate gaze
well~\cite{wang2003single,wood2014eyetab,park2018landmarks}. FOCUS starts
from this measured approximation and refines it into per-eye gaze estimates, so
existing corpora can be annotated without being recaptured.
Figure~\ref{fig:teaser} shows the result for a natural two-person
conversation.

The optical axis measured from the iris differs from the line of sight by a
subject-specific angle, kappa, which calibration normally recovers by having
the subject fixate known targets~\cite{frontiers2024calibration,liu2023kappa}.
Our observation is that a calibrated multi-view capture already contains
everything such a calibration needs. Its cameras and enclosure are known 3D
points, and fiducial tags and other participants can be localized in the same
frame. We call them \emph{fixation anchors}. FOCUS segments stable fixation
runs from the uncorrected binocular directions, treats the anchors near each
run as candidate fixation points, and fits one horizontal and one vertical
offset per subject by minimizing the angular residual to the candidates,
softly assigning each run to its best-matching candidate. It never needs to
know when an anchor was fixated or which one. The fit assumes that enough
runs, in different directions, fixate near an anchor, and that the other runs
do not miss the anchors consistently in one direction, which is the main
limitation of the approach. In practice the rig itself, its cameras
or the screen for ETH-XGaze, sufficed on all three rigs we evaluate. The fitted offset gives
a corrected direction for every frame, and the most probable anchor gives a
metric 3D fixation point for each retained group.

A constant offset cannot remove the error that varies from frame to frame:
keypoint detection and triangulation degrade at oblique gaze and viewing
angles, when the eyelid covers part of the iris, and when few cameras see
the eye. The final stage of FOCUS is therefore
a learned model that takes the noisy rays computed from the detected
keypoints and refines them in every frame. Instead of regressing gaze from
annotated eye images, it sees only these rays and is pretrained on eye-tracker recordings
from VR headsets~\cite{lohr2023gazebasevr}, which need no manual annotation,
and fine-tuned on $36$ labeled AVA-256 training subjects. As eye tracking
becomes standard in headsets, such recordings will keep growing while
annotated gaze images remain expensive.

We evaluate FOCUS against raw optical gaze, a fixed population offset, and
off-the-shelf appearance-based estimators, L2CS and two pretrained GaT
variants~\cite{abdelrahman2022l2cs,vuillecard2025gat}, on three rigs: GazeEval, a set of
target-labeled captures recorded for this paper in a $94$-camera dome,
$126$ held-out AVA-256 subjects, and the $80$ subjects in ETH-XGaze's
labeled training split. The non-oracle FOCUS fit uses no evaluation-target assignments, and the learned correction is scored only on subjects
it was not trained on. Accuracy uses shared finite-output support after
reference validity and temporal selection; coverage uses the eligible set
before intersection. All-target output availability is reported separately.
FOCUS has the lowest
mean among the methods in Table~\ref{tab:main} on all three rigs. On AVA-256 it
improves on the target-calibrated eyeball model on the common settled frames.

Our contributions are the following.
\begin{enumerate}
  \item We show that the optical axis from detected iris keypoints, which are
        easy to annotate, is a good proxy for gaze and a strong prior for
        gaze calibration.
  \item A target-free estimate of the optical-to-visual offset from fixation
        anchors, the known 3D points that any calibrated capture already
        contains, treated as latent candidates. It runs on three rigs without
        target-based calibration and backfills gaze directions and anchor
        fixation points for existing multi-view datasets.
  \item A learned refinement of the noisy geometric rays in every frame,
        pretrained on eye-tracker recordings that need no image annotation.
        It yields larger angular-error reductions for eccentric than frontal
        gaze and improves rigs that contributed no gaze labels to training.
\end{enumerate}

\section{Related Work}
\label{sec:related}

\paragraph{Appearance-based gaze direction.}
Appearance-based methods regress a direction from eye or face
crops~\cite{abdelrahman2022l2cs,cheng2024appearance,kellnhofer2019gaze360,
smith2013columbia,zhang2017mpiifacegaze,zhang2020ethxgaze}, anchored by gaze
labels. Few-shot adaptation~\cite{park2019faze}, contrastive
pretraining~\cite{du2023congaze}, and weak supervision from other geometric
signals~\cite{kothari2021weakly,vuillecard2025gat} reduce but do not remove
this dependence. GaT combines image and video inputs and adds pseudo-3D
labels from 2D gaze-following annotations~\cite{vuillecard2025gat}, and
UniGaze improves cross-domain transfer by self-supervised pretraining on
in-the-wild faces~\cite{qin2026unigaze}. FOCUS needs no gaze-labeled
images of the evaluated subject: its kappa fit uses only calibrated geometry, and its refinement model
consumes rays rather than images.

\paragraph{Model-based gaze and eye landmarks.}
Model-based methods recover an optical axis by fitting explicit eye geometry
to iris or pupil contours~\cite{wang2003single,wood2014eyetab,li2014model,
lian2019multiview,mokatren2023gaze,shen2026geometric}, and eye-region
landmarks learned from synthetic images can drive such estimators in
unconstrained settings~\cite{park2018landmarks,wood2016unityeyes}. Near-eye
methods add glint-free fitting~\cite{swirski2013glintfree}, refraction-aware
models~\cite{dierkes2019refraction}, or dedicated
illumination~\cite{deflectometry2025}. Our raw estimate belongs to this
family, and the target-calibrated explicit eyeball
model~\cite{schwartz2020eyes} is our calibrated reference on AVA-256. FOCUS instead
estimates the optical-to-visual correction from the capture rig rather than
from calibration targets.

\paragraph{Calibration-free kappa estimation.}
Nagamatsu et al.\ estimate horizontal kappa for both eyes with a
corneal-reflection tracker by requiring the visual axes to meet on the
display~\cite{nagamatsu2010calibfree}, and Liu et al.\ impose binocular
intersection at a single fixation in a near-eye infrared
setup~\cite{liu2023kappa}. Implicit methods replace the target with
saliency~\cite{hiroe2018saliency,hiroe2023saliency}, probable
targets~\cite{kasprowski2019implicit}, or task structure such as tool-tissue
contact~\cite{surggaze2026}. Otherwise, personal calibration still depends on
known stimuli~\cite{frontiers2024calibration}. FOCUS uses passive multi-view
iris measurements, draws candidates from the calibrated enclosure rather than
a display, and marginalizes candidate identity across fixation runs, without
infrared glints.

\paragraph{Temporal gaze models.}
Video-based estimators aggregate eye appearance over
frames~\cite{palmero2018recurrent,kellnhofer2019gaze360}, use screen
content~\cite{park2020eve}, or model eye-movement
dynamics~\cite{wang2019neuro}, and generic filters smooth noisy
gaze~\cite{casiez2012oneeuro}. The refinement model of FOCUS instead operates on
calibrated per-eye rays and is pretrained on VR eye-tracker
recordings~\cite{lohr2023gazebasevr}.

\paragraph{Multi-view gaze and gaze targets.}
Multi-view methods estimate gaze at a distance from eye, head, and body
coordination~\cite{nonaka2022afar}, aggregate view-dependent
appearance~\cite{lian2019multiview}, or predict 2D gaze targets per view from
labels~\cite{miao2025mvgt}. Closest to our setting, Self-MVGTE localizes a 3D
gaze target without target-scene annotations by triangulating one mid-eye
position and averaging monocular directions from a supervised gaze
model~\cite{chen2026selfmvgte,vuillecard2025gat}, guided by pseudo labels
and learned scene features~\cite{ryan2025gazelle,oquab2023dinov2,lin2025da3}.
Self-MVGTE predicts where a person looks from a learned gaze direction,
whereas FOCUS measures the direction, fitting a subject-specific kappa from
iris geometry alone and selecting fixation points from the known capture
geometry rather than scene semantics.
Gaze following localizes targets in the image
plane~\cite{recasens2015gazefollow,chong2020videoattention,
tonini2023objectaware,tafasca2024sharingan} or lifts them to 3D with
depth~\cite{hu2023gfie,horanyi2023where3d}, and screen-based and
stereo-infrared systems recover a point of regard on a known plane or with
glints~\cite{park2020eve,funesmora2014eyediap,hennessey2009binocular,
shih2004stereo}. Because vergence error grows with
distance~\cite{pijpaert2025vergence}, FOCUS does not intersect free rays but
selects points from calibrated geometry.

\paragraph{Multi-view human-capture datasets.}
Calibrated multi-view human-capture datasets include Panoptic~\cite{joo2015panoptic}, HUMBI~\cite{yu2020humbi},
RenderMe-360~\cite{pan2023renderme360}, MultiFace~\cite{wuu2022multiface},
NeRSemble~\cite{kirschstein2023nersemble}, AVA-256 and
Goliath~\cite{martinez2024codec}, DNA-Rendering~\cite{cheng2023dnarendering},
and Embody 3D~\cite{mclean2025embody3d}, together more than $2{,}500$
subjects and roughly 600 subject-hours of synchronized multi-view video.
AVA-256 supplies labeled gaze sequences and the target-calibrated eyeball
model used here. FOCUS can annotate unlabeled recordings that resolve
the iris with per-eye gaze and fixation points.

\section{Method}
\label{sec:method}

\begin{figure}[t]
  \centering
  \includegraphics[width=\textwidth]{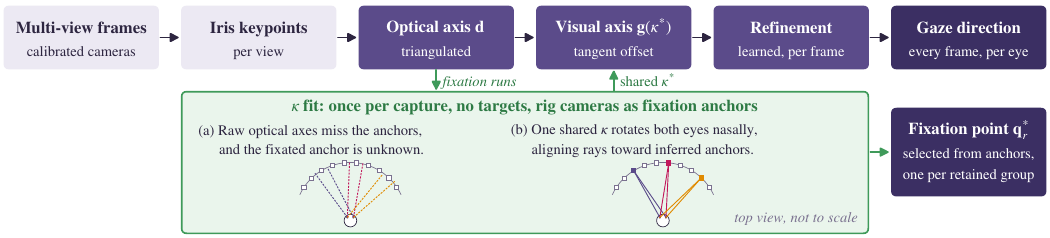}
  \caption{FOCUS pipeline. Top: triangulated iris keypoints yield optical
  axes $\mathbf{d}$; the fitted offset gives visual axes
  $\mathbf{g}(\boldsymbol{\kappa}^{*})$ (Eq.~\ref{eq:kappa-transform}), then
  learned refinement. Bottom: one capture-level $\boldsymbol{\kappa}$ is
  fitted from stable fixation runs, illustrated with camera anchors. (a)~Raw axes miss
  the anchors; fixation assignments are unknown. (b)~The shared offset
  rotates both eyes nasally toward each run's inferred anchor, its fixation
  point $\mathbf{q}^{*}_{r}$.}
  \label{fig:method}
\end{figure}

FOCUS estimates a visual direction for each eye in every frame and a metric
3D fixation point for each retained group with candidates from synchronized calibrated
cameras (Fig.~\ref{fig:method}). It triangulates iris keypoints, estimates
each eye's optical axis, finds stable fixation runs, and fits the subject's
optical-to-visual offset, kappa, against fixation anchors, known 3D points
that the subject is likely to look at. A learned model then refines the
resulting rays in every frame from the rays alone. The fit uses calibrated anchor geometry, but no gaze labels or
fixated-target assignments from the evaluated subject.

\subsection{Iris and eyelid keypoints}
\label{sec:method:detection}

Every camera $c$ has a projection
$\mathbf{P}_c=\mathbf{K}_c[\mathbf{R}_c\mid\mathbf{t}_c]$ from a shared
metric world frame to undistorted image coordinates. Keypoints are detected
independently in every view on a $2048\times2048$ face crop by a
high-resolution Sapiens-1B~\cite{khirodkar2024sapiens} with a parallel
convolutional branch. It predicts $344$ face and
body keypoints with confidences. It is initialized from Sapiens pretrained
on large-scale human images and fine-tuned on dome captures whose keypoints
were annotated in 3D and reprojected into every view, so its labels are
consistent across views. None of its labels involve gaze, and no GazeEval or
ETH-XGaze images were used in training. FOCUS uses $18$ iris landmarks (a center and eight border points
per eye), $28$ lash-line points, and eight face reference points.

\subsection{Robust multi-view triangulation}
\label{sec:method:triangulation}

Each landmark is triangulated independently from the views in which its
confidence exceeds $0.3$, using RANSAC over camera pairs followed by
confidence-weighted, iteratively reweighted least squares over the inlier
views (details in the supplementary material). Frames without valid iris
geometry for both eyes do not enter the kappa fit.

\subsection{Optical axis and eyelid state}
\label{sec:method:inputs}

For eye $e\in\{L,R\}$ and frame $i$, the reconstructed iris center gives
$\mathbf{o}^{e}_{i}\in\mathbb{R}^3$. The eight border points approximate a circle
in a plane, whose normal we estimate with exhaustive three-point RANSAC
($0.5$\,mm inlier threshold, at least four inliers) followed by an SVD refit.
Oriented by the head-forward direction, this unit normal $\mathbf{d}^{e}_{i}$ is
the optical axis. Blinks are detected from eyelid (lash-line) keypoints:
the eye aspect ratio marks full blinks below $0.20$ and partial blinks from
$0.20$ to $0.35$. Lash points
are not available in every dataset, and a held squint or wink lasts longer
than a blink, so a \emph{binocular-consistency flag} also marks visual axes
that disagree by more than $20$\textdegree{} (supplementary material).
Both eyes fixate one point, so their visual axes differ only by the
convergence angle, which stays below $20$\textdegree{} for the surveyed
targets. A larger disagreement is a quality warning, often associated with
an incorrectly localized iris border or ghost keypoints on an occluded eye;
it is not an independent eye-state label. Full-blink frames are excluded
from the fixation runs (Sec.~\ref{sec:method:runs}) and therefore from the
kappa fit. The learned model (Sec.~\ref{sec:method:refinement}) processes
all frames with usable input rays. The consistency flag is kept separate
from the ray estimates and can be used to reject unreliable annotations.

\subsection{Fixation runs}
\label{sec:method:runs}

The kappa fit uses stable fixation runs (spatial groups on ETH-XGaze), because a
run repeatedly constrains the same unknown point. Runs are detected before
kappa fitting from the uncorrected cyclopean direction, the normalized sum of
the two optical axes, smoothed with a confidence-weighted five-frame window.
The noise level $\sigma$ of the angular steps between consecutive frames is
estimated robustly from the quietest $80\%$ of steps, and a step larger than
$\max(1.5^\circ, 6\sigma)$ marks a saccade, which excludes the frames around
it. A run is a saccade-free stretch in which both irises have confidence of
at least $0.3$, allowing gaps of up to five frames. Runs shorter than ten
frames, or with summed confidence below six, are discarded.

\subsection{Optical-to-visual offset}
\label{sec:method:kappa}

For each eye and frame, we construct two orthonormal tangents perpendicular to
$\mathbf{d}^{e}_{i}$: the nasal tangent $\mathbf{n}^{e}_{i}$, the projection of the
iris-to-glabella direction, and the vertical tangent $\mathbf{u}^{e}_{i}$,
anchored to the local head frame. A subject-level offset
$\boldsymbol{\kappa}=(\kappa_h,\kappa_v)$ produces the corrected direction

\begin{equation}
  \mathbf{g}^{e}_{i}(\boldsymbol{\kappa}) =
  \operatorname{normalize}\!\left(
    \mathbf{d}^{e}_{i}
    + \tan(\kappa_h)\mathbf{n}^{e}_{i}
    + \tan(\kappa_v)\mathbf{u}^{e}_{i}
  \right).
  \label{eq:kappa-transform}
\end{equation}

\subsection{Kappa from fixation anchors}
\label{sec:method:candidates}

A fixation anchor is any 3D point whose position is known in the capture frame
and that a subject is plausibly looking at: a camera or a point on the
enclosure surface, a detected object such as a fiducial tag, or the eyes of
another person in the scene. Each fixation run $r$
receives as candidates the anchors within a $20$\textdegree{} cone around its
raw binocular direction,
$\mathcal{Q}_r=\{\mathbf{q}_{rc}\}_{c=1}^{C_r}$, and the prior weight of
each candidate reflects how well both irises are visible while the subject
faces it. Runs with no anchor in the cone are left out. FOCUS relies on the
\emph{anchor assumption}: among the runs with candidates, enough runs in
different directions fixate at or near one of their candidates, and the runs
that fixate something else do not miss their candidates consistently in one
direction. In our experiments the
anchors come from the calibrated rig alone: its cameras and enclosure, or the
screen for ETH-XGaze (Sec.~\ref{sec:exp:datasets}). These anchors alone yield
an offset for all $10$ GazeEval captures, all $126$ AVA-256 test subjects, and
all $80$ subjects in ETH-XGaze's labeled training split. We do not add the
GazeEval tags, because they were placed for this evaluation, whereas cameras
exist in every rig.

Diverse fixation directions and informative anchor layouts can constrain
the shared two-parameter offset. A wrong offset rotates the rays of all runs
in the same way, so they cannot all point at candidates unless the candidate
layout happens to repeat that shift. The horizontal component also changes
vergence: rotating both visual axes nasally moves the point where they meet in
depth, providing a depth cue for $\kappa_h$. This also makes the horizontal component tolerant of
fixations beside an anchor, because a nearby point on the enclosure lies at
almost the same depth and implies almost the same vergence (supplementary
material). The vertical component mainly changes elevation but need not preserve
vergence; its constraint from candidate layout can be weak. Because $\kappa$ minimizes
residuals of measured optical axes, it also absorbs systematic detector and
refraction bias, so we treat it as an effective optical-to-visual correction
rather than as anatomical kappa.

For candidate $c$, the run loss is the median over frames of the mean
left-eye and right-eye angular residual

\begin{equation}
  \ell_{rc}(\boldsymbol{\kappa}) =
  \underset{i\in r}{\operatorname{median}}
  \frac{1}{2}\!\left[
    \angle\!\left(\mathbf{g}^{L}_{i},
      \mathbf{q}_{rc}-\mathbf{o}^{L}_{i}\right)
    +
    \angle\!\left(\mathbf{g}^{R}_{i},
      \mathbf{q}_{rc}-\mathbf{o}^{R}_{i}\right)
  \right],
  \label{eq:candidate-loss}
\end{equation}

where the median limits the influence of tracking failures and transition
frames. We marginalize candidate identity with the soft minimum

\begin{equation}
  \mathcal{L}_r(\boldsymbol{\kappa}) =
  -\tau\log\sum_{c=1}^{C_r}\pi_{rc}
  \exp\!\left(-\ell_{rc}(\boldsymbol{\kappa})/\tau\right),
  \label{eq:soft-objective}
\end{equation}

where $\pi_{rc}$ is the normalized candidate prior. The soft minimum has no
component for a run that fixates none of its candidates. Such a run is still
assigned to its best-matching candidate and pulls the offset toward it, which
is why the anchor assumption requires these misses not to share a direction.
We fit one offset per subject

\begin{equation}
  \boldsymbol{\kappa}^{*} =
  \arg\min_{\boldsymbol{\kappa}}
  \frac{1}{|\mathcal{R}|}
  \sum_{r\in\mathcal{R}}
  \mathcal{L}_r(\boldsymbol{\kappa}),
  \label{eq:global-fit}
\end{equation}

where $\mathcal{R}$ is the set of runs with at least one candidate. We call
the fitted offset, and the directions it gives, \emph{soft kappa}. The
temperature $\tau=0.5$\textdegree{} sets how strongly the soft minimum prefers
the best candidate: a $2$\textdegree{} larger run loss gives an $e^{-4}\approx2\%$
likelihood factor relative to the best candidate. Posterior odds also depend
on the priors. We minimize Eq.~\eqref{eq:global-fit} by exhaustive
search over $\kappa_h\in[0,15]$\textdegree{} and
$\kappa_v\in[-3,3]$\textdegree{} on a $0.25$\textdegree{} grid. These
bounds allow a predominantly nasal optical-to-visual offset and a smaller
vertical correction~\cite{guestrin2006general,hashemi2010kappa}. The symmetric
vertical bound regularizes the weakly determined fit; it does not assert a
zero population mean and is distinct from the fixed-prior baseline of
Sec.~\ref{sec:exp:baselines}. At the fitted offset, the
posterior mode gives the run-level fixation point

\begin{equation}
  \mathbf{q}^{*}_r =
  \arg\min_{\mathbf{q}_{rc}\in\mathcal{Q}_r}
  \left[
    \ell_{rc}(\boldsymbol{\kappa}^{*})
    -\tau\log\pi_{rc}
  \right].
  \label{eq:map-point}
\end{equation}
The fit thus outputs a corrected direction
$\mathbf{g}^{e}_{i}(\boldsymbol{\kappa}^{*})$ for every eye and frame, which
the learned model refines (Sec.~\ref{sec:method:refinement}), and a
fixation point $\mathbf{q}^{*}_r$ for each retained group; refined rays
need not pass through this point.

\subsection{Learned gaze refinement}
\label{sec:method:refinement}

The kappa fit corrects a constant offset, but detector and triangulation
errors also vary with gaze angle, eyelid occlusion, and view support. To
compensate, a learned model maps windows of soft-kappa rays to refined
per-eye visual directions. For each frame and eye it receives the
soft-kappa direction, its validity, the eye position, and the timestamp. It
never sees images, raw optical rays, or per-view quality measures, whose
distributions differ between rigs. All inputs are expressed in a
canonical head frame centered between the eyes, so the model does not depend
on the capture rig. A shared per-eye encoder, within-frame attention
between the eyes, and a four-layer bidirectional transformer of width $192$
operate over windows of up to $2.13$\,s ($1.67$\,s for the $90$\,Hz AVA-256
sequences), which also lets the model fill missing
frames. A single-frame version, trained and applied on one-frame windows, is used for the isolated frame groups of ETH-XGaze.

We pretrain on GazeBaseVR~\cite{lohr2023gazebasevr}, a binocular eye-tracker
corpus recorded in VR (\emph{VR pretraining}), using its recorded gaze as clean targets and inputs
corrupted with gaps, blinks, drift, jitter, eyelid-dependent bias, outliers,
and gain errors that mimic soft kappa. We then fine-tune on soft-kappa
sequences of $36$ AVA-256 training subjects, supervised by ground truth on
\emph{reliable frames}, which exclude the $0.3$\,s after each target jump and
targets more than $45$\textdegree{} from head-forward. Fine-tuning directly on these labels improves AVA-256 but degrades GazeEval
(supplement, \emph{Ablations of the learned model}), presumably because the model absorbs
biases specific to AVA-256, such as its target layout. We therefore subtract each training
subject's median per-eye offset from the labels (\emph{offset removal}), so
only corrections that vary within a capture remain, and randomly rotate each
window ($15$\textdegree{} standard deviation in yaw and pitch,
\emph{rotation augmentation}). Architecture and training details are in
the supplementary material.


\section{Experiments}
\label{sec:exp}

\subsection{Datasets}
\label{sec:exp:datasets}

GazeEval consists of target-labeled captures of $10$ subjects, one session
each, recorded to evaluate gaze recovery under real capture conditions. The
dome has $94$ synchronized $30$\,fps color cameras ($30$ aimed at the head,
$64$ covering the volume), diffuse illumination, and no infrared or
eye-tracking hardware. In each capture, the subject fixates nine surveyed cameras,
early and late in the session, and seven fiducial tags inside the dome, so the targets span the
enclosure and the interior. Each session also includes free-roaming and
target-switching segments.

AVA-256 provides labeled sequences for training the refinement model and a
large set of held-out test subjects. Of the $256$ released subject captures, we use
the $176$ with complete multi-view inputs. The subject-disjoint split assigns
$36$ to model fitting, $4$ to checkpoint selection, $10$ to frozen validation,
and $126$ to testing, on which all main AVA-256 results are reported.
Candidate points lie on the calibrated camera hull, with
triangulation inliers or per-camera iris confidence providing visibility
evidence.

ETH-XGaze~\cite{zhang2020ethxgaze} tests the geometric stage and single-frame refinement
in a different capture configuration. We evaluate all $80$ subjects in its labeled training
split, out of $110$ participants in the dataset, without training on their
gaze labels. We triangulate 2D iris landmarks using a fixed eight-camera
subset (1, 3, 5, 7, 10, 12, 14, 16), chosen for diverse frontal views,
and sample evenly spaced complete synchronized groups. Image baselines
instead choose up to eight frontal views per group from all $18$ cameras.
Because these inputs are isolated
frame groups rather than video sequences, we group observations spatially
instead of detecting temporal fixation runs: each group is assigned to a
$100$\,mm cell according to the intersection of the cyclopean raw ray with
the calibrated screen. Since subjects look at a screen, the anchors are a
$50$\,mm lattice of points on the calibrated screen, whose position is known,
with uniform prior weights. As on the other rigs, the fit never uses which
target is shown or when.

\subsection{Baselines and evaluation protocol}
\label{sec:exp:baselines}
\label{sec:method:evaluation}

We first compare the enclosure-based correction with two estimates that use
the same reconstructed iris geometry and the tangent-frame transformation of
Eq.~\eqref{eq:kappa-transform}. The \emph{raw optical} baseline uses the
uncorrected iris-plane normals, $\boldsymbol{\kappa}=(0^\circ,0^\circ)$,
while the \emph{fixed prior} applies
$\boldsymbol{\kappa}=(5^\circ,1.5^\circ)$: nasal and superior corrections
of the outward gaze ray. Positive $\kappa_v$ follows the head-up tangent
$\mathbf{u}$. The fovea's typical retinal displacement, $4$--$5^\circ$
temporal and $1.5^\circ$ inferior, has the opposite sign when expressed as
an outward visual direction~\cite{guestrin2006general}. The \emph{soft kappa} estimate instead fits
the offset from the capture enclosure (Eq.~\eqref{eq:global-fit}), and the
complete \emph{FOCUS} pipeline adds the learned refinement. For
appearance-based comparisons, we use the public Gaze360-pretrained
L2CS-Net~\cite{abdelrahman2022l2cs} and two pretrained Gaze Transformer
(GaT) variants~\cite{vuillecard2025gat}, without network fine-tuning on our captures.
\emph{GaT--Gaze360} is trained on Gaze360, and \emph{GaT--ST-WSGE}
additionally self-trains on GazeFollow's 2D target annotations. Both run a
Swin3D-T in image mode. Their predictions from up to eight ranked views are
averaged in the world frame after a zero-roll viewing-ray rotation at the
eye midpoint on AVA-256 and GazeEval. ETH uses its inverse face-normalization
rotation. GaT follows Gaze360's viewing-ray-centered eye coordinates, not
fixed optical-camera axes~\cite{kellnhofer2019gaze360,vuillecard2025gat}.
Our crops, image-vertical roll reference, and multi-view fusion remain
capture adaptations (supplementary material). For L2CS and GaT, one predicted
direction is repeated for scoring
against the two eye-specific target directions, not inferred separately per
eye. For the main GaT comparison, we fit one shared head-frame yaw/pitch
offset per variant using only the same $36$ AVA-256 fitting subjects as the
FOCUS refinement model. The offsets are applied after view fusion and
frozen for every evaluation subject and rig; no checkpoint-selection,
validation, or evaluation labels enter fitting. This is a constant
post-processing correction, not network fine-tuning (supplementary material).
On AVA-256, we also compare with the target-calibrated
explicit eyeball model (EEM)~\cite{schwartz2020eyes} released with the
dataset, which needs a per-subject calibration session with known targets.

During a target transition, the reference direction may change before the
observer's gaze has settled. Our temporal selection aims to reduce this
source of ambiguity. On AVA-256, we exclude $0.3$\,s after per-segment
changes larger than $2$\textdegree{} in eye-relative target direction.
GazeEval labels already retain the central $60\%$ of each target segment,
within which this rule removes no additional frames. The timing proxy and
its limitations are detailed in the supplement. To separate estimation
quality from annotation rejection, we score shared finite predictions
before optional quality filtering and report coverage separately.

The eligible/reference sets contain $178{,}752$ AVA-256 frames,
$21{,}293$ GazeEval frames, and $4{,}820$ ETH-XGaze groups. ETH retains
its original reference-scored groups from the $6{,}400$ sampled groups;
its isolated observations have no temporal exclusion. Accuracy uses only
frames on which every available method returns finite errors for both
eye-specific targets. This gives $154{,}531$ common AVA-256 frames
($86.4\%$ of the eligible set) and all eligible GazeEval and ETH-XGaze
observations. The comparison therefore remains conditional on valid
references and shared finite outputs, rather than measuring accuracy on
all recorded frames.

Coverage in Table~\ref{tab:main} is each method's output fraction over the
\emph{eligible set}, before taking the all-method intersection. The
supplement retains archived all-target annotation-policy availability,
native-support scores and separate frame-selection diagnostics. Those
output policies and denominators differ from the primary comparison and
are not interchangeable.

Our evaluation follows the retrospective annotation setting. Kappa is fitted
from all fixation runs of a capture (Sec.~\ref{sec:method:runs}) using
calibrated rig geometry without per-frame target identities, target
assignments, or gaze labels, before that recording is scored, while the refinement model is trained with labels from other subjects
(Sec.~\ref{sec:method:refinement}).

Gaze-direction accuracy is measured by angular error in degrees. Following
subject-level aggregation used in gaze
research~\cite{zhang2019mpiigaze,tonsen2020invisible}, we first average errors
within each capture or subject and then report the mean across captures or
subjects, giving each equal weight, and also the median of their median
errors. Differences, computed before rounding, are means of per-subject (or per-capture) differences in
mean error and are significant at the $95\%$ level unless stated otherwise.
The supplementary material gives all paired intervals, from $10{,}000$
bootstrap resamples of whole subjects or captures. Fixation-point errors are
Euclidean distances to surveyed targets, with separate scored-run support
and frame/run aggregation detailed in the supplementary material.

\subsection{Results}
\label{sec:exp:crossdataset}

\begin{figure}[!t]
  \centering
  \includegraphics[width=\textwidth]{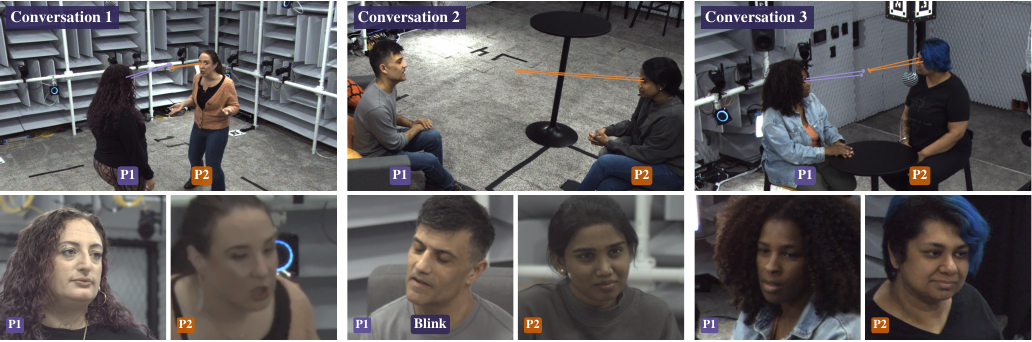}
  \caption{FOCUS on three Embody 3D conversations~\cite{mclean2025embody3d}.
  Kappa fitted on each person's solo body-pose segments stays fixed; rays
  include learned refinement. Top: wide views; bottom: simultaneous face
  close-ups. Colors identify participants. Blinks are detected from eyelid keypoints.}
  \Description{Three columns, one per conversation. Each contains a wide
  camera view with colored gaze rays and two corresponding face close-ups.}
  \label{fig:embody}
  \label{fig:qualitative}
\end{figure}

Across three capture rigs, FOCUS reduces the error of raw optical rays and
achieves the lowest mean angular error among the methods in
Table~\ref{tab:main}. We next examine how offset fitting and learned
refinement contribute to this result, and where their benefits are limited.

\begin{table}[t]
  \centering
  \compacttable
  \setlength{\tabcolsep}{2pt}
  \adjustbox{max width=\linewidth}{%
  \begin{tabular}{@{}lcccccc@{}}
    \toprule
    & \multicolumn{2}{c}{AVA-256 ($126$)}
    & \multicolumn{2}{c}{GazeEval ($10$)}
    & \multicolumn{2}{c}{ETH-XGaze ($80$)} \\
    \cmidrule(lr){2-3} \cmidrule(lr){4-5} \cmidrule(lr){6-7}
    Method & Mean / median $\downarrow$ & Cov. (\%)
           & Mean / median $\downarrow$ & Cov. (\%)
           & Mean / median $\downarrow$ & Cov. (\%) \\
    \midrule
    Raw optical & 10.67 / 7.73 & 97.8 & 8.41 / 8.01 & 100 & 11.46 / 10.33 & 100 \\
    Fixed prior & 9.28 / 6.41 & 97.8 & 6.27 / 5.50 & 100 & 11.16 / 9.88 & 100 \\
    L2CS & 15.60 / 13.11 & 96.5 & 10.34 / 11.05 & 100 & 9.84 / 7.91 & 100 \\
    GaT--Gaze360 + train offset & 11.15 / 7.73 & 91.1 & 6.64 / 6.10 & 100 & 15.55 / 14.86 & 100 \\
    GaT--ST-WSGE + train offset & 11.66 / 8.93 & 91.1 & 7.73 / 8.20 & 100 & 8.60 / 7.57 & 100 \\
    EEM (target-calibrated) & 9.77 / 7.66 & 92.7 & --- & --- & --- & --- \\
    \midrule
    Soft $\kappa$ & 9.72 / 6.62 & 97.8 & 5.14 / 3.56 & 100 & 9.44 / 8.38 & 100 \\
    FOCUS & \textbf{8.70 / 5.47} & 97.8
      & \textbf{4.99 / 3.33} & 100 & \textbf{8.25 / 6.82}$^\dagger$ & 100 \\
    \bottomrule
  \end{tabular}%
  }
  \caption{Cross-rig angular error (mean of subject means / median of
  subject medians, degrees) on shared reference frames/groups: $154{,}531$
  AVA-256, $21{,}293$ GazeEval, $4{,}820$ ETH-XGaze. Coverage (\%) uses
  eligible references before intersection (Sec.~\ref{sec:method:evaluation}).
  GaT: one shared offset per model, fitted on $36$ AVA-256 training subjects.
  Bold: lowest error. $^\dagger$Single-frame refinement on ETH-XGaze.}
  \Description{Shared-frame angular errors and eligible-reference output
  coverage on three datasets.}
  \label{tab:main}
\end{table}

\paragraph{Comparison across rigs.}
On AVA-256, FOCUS improves on the target-calibrated EEM by
$1.07$\textdegree{} $[0.64,1.48]$, with lower mean error for $91$ subjects.
FOCUS achieves lower mean angular error than GaT--Gaze360 on GazeEval
($4.99$\textdegree{} versus $6.64$\textdegree{}), although the paired
difference is not statistically significant. Its overall advantage is
limited by the downward-target segment, where FOCUS has substantially
larger errors. We hypothesize that downward gaze challenges explicit iris
localization and triangulation, whereas GaT predicts gaze directly from
image appearance. The GazeEval paired difference is
$-1.65$\textdegree{} $[-3.40,+0.17]$. On ETH-XGaze, the GaT--ST-WSGE
comparison is also not significant ($-0.35$\textdegree{} $[-0.84,+0.13]$).
Both GaT variants use the shared training-only offsets described above.
Capture-adaptation details are in the supplement.

\paragraph{Contribution of offset fitting.}
The fixed-prior comparison isolates the value of fitting a subject-specific
offset. Soft kappa improves on the fixed prior by
$1.14$\textdegree{} on GazeEval and $1.72$\textdegree{} on ETH-XGaze,
but is $0.44$\textdegree{} worse than it on AVA-256
(Table~\ref{tab:main}). A target-supervised
constant-kappa oracle on the same frames reaches $4.81$\textdegree{},
$8.79$\textdegree{}, and $8.68$\textdegree{}, respectively, leaving gaps
of $0.32$\textdegree{}, $0.65$\textdegree{}, and $1.04$\textdegree{}
to soft kappa. It fits one shared kappa per subject to those scored targets
within the same bounds: an optimistic in-sample reference, not held-out
accuracy or a refinement ceiling (supplement).

To test fitting without instructed anchor fixations, we refit kappa on
GazeEval using uncued gaze alone ($40$\,s of free viewing and blinking).
We detect no mean-error change on the target frames
($0.00$\textdegree{} $[-0.14,+0.19]$), and $\kappa_h$ stays within
$0.5$\textdegree{} of the full fit for nine of ten subjects. In free
viewing, $71\%$ of frames lie within $5$\textdegree{} of a camera ($26\%$
for random directions), so the rig supplies anchors without instruction.
Error is higher for interior tags than for enclosure-camera targets
($7.00$\textdegree{} versus $4.56$\textdegree{}). This may reflect
depth-dependent error, but depth cannot be isolated because target distance,
gaze direction, and target type vary together. The anchor-selected fixation
points returned by the fit are evaluated in the supplementary
material.\label{sec:exp:points}

\paragraph{Contribution of learned refinement.}
Starting from the fitted rays, refinement lowers the common-frame AVA-256
mean from $9.72$\textdegree{} to $8.70$\textdegree{}, improving $124$ of
$126$ subjects. Its gains on GazeEval and ETH-XGaze are $0.15$\textdegree{}
and approximately $1.2$\textdegree{}, respectively. Both rigs contributed
no gaze labels to training. Thus the model transfers a
correction of noisy binocular rays rather than a rig-specific target
calibration.

\begin{figure}[t]
  \centering
  \includegraphics[width=.65\linewidth]{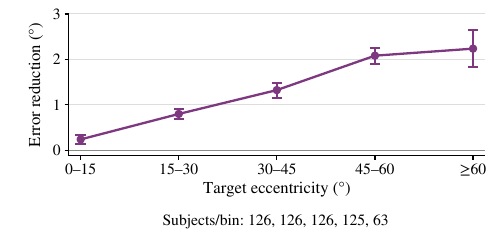}
  \caption{Paired mean-error reduction from soft kappa to FOCUS by
  head-relative target eccentricity on AVA-256 (Table~\ref{tab:main}).
  Positive is better; bars show pointwise $95\%$ whole-subject bootstrap
  intervals. Subject counts are shown; frame counts and absolute errors
  are in the supplement.}
  \Description{The paired refinement gain of FOCUS over soft kappa grows
  from about 0.2 degrees for frontal targets to about 2 degrees beyond
  45 degrees of eccentricity, with uncertainty and subject counts.}
  \label{fig:eccentricity}
\end{figure}

The refinement gains vary with gaze direction. Figure~\ref{fig:eccentricity}
bins the same AVA-256 frames by target angle from tracked head-forward.
Refinement reduces error in every bin. For the $125$ subjects with frames
in both ranges, the gain is $2.15$\textdegree{} at $\geq45$\textdegree{}
versus $0.56$\textdegree{} below $30$\textdegree{}: a paired difference of
$1.58$\textdegree{} $[1.39,1.77]$. This measures error reduction, not
correction magnitude or camera-view obliqueness. Absolute error remains
high at extreme eccentricities (supplementary material).

Finally, Table~\ref{tab:main-ablation} reports the no-refiner baseline and a
separately trained single-frame variant, which is not a same-weight
ablation of temporal attention. On shared frames, single-frame minus full mean error is
$-0.02$\textdegree{} on AVA-256 ($[-0.05,+0.01]$) and
$-0.01$\textdegree{} on GazeEval ($[-0.25,+0.24]$); neither paired interval excludes zero. On
GazeEval the windowed model has the lower median and a significant gain
over fitted kappa, whereas the single-frame model's gain is not significant
(supplementary material).

\begin{table}[t]
  \centering
  \compacttable
  \setlength{\tabcolsep}{4pt}
  \begin{tabular}{lcc}
    \toprule
    Variant & AVA-256 & GazeEval \\
    \midrule
    Fitted $\kappa$, no refiner & 9.72 / 6.62 & 5.14 / 3.56 \\
    FOCUS (single-frame) & 8.68 / 5.32 & 4.98 / 3.54 \\
    FOCUS (full windows) & 8.70 / 5.47 & 4.99 / 3.33 \\
    \bottomrule
  \end{tabular}
  \caption{Refinement and single-frame comparison on the AVA-256 and
  GazeEval frames of Table~\ref{tab:main}. Errors: mean of subject means /
  median of subject medians (degrees). The single-frame variant is
  separately trained, not a test-time temporal ablation.}
  \Description{Matched no-refinement, single-frame variant and full-window
  FOCUS angular errors on AVA-256 and GazeEval.}
  \label{tab:main-ablation}
\end{table}

\label{sec:exp:ava}

\subsection{Natural conversations without targets}
\label{sec:exp:natural}

To illustrate the intended application beyond instructed fixations, we apply
FOCUS to a two-person conversation (Fig.~\ref{fig:teaser}). Each person's
offset is fitted only on the preceding solo segment and then applied, with the
refinement, to the conversation. Figure~\ref{fig:embody} shows three further
Embody 3D conversations; the supplement details capture segments
and reports how often each person looks at the other. The examples are
qualitative because no ground-truth targets exist. The supplementary videos
show these conversations in full.


\section{Limitations}
\label{sec:limitations}

FOCUS relies on the anchor assumption (Sec.~\ref{sec:method:candidates}).
Fixations beside an anchor cost little (supplementary material), but the fit
degrades when few runs have an anchor nearby, or when a subject mostly looks
at unmodeled objects or consistently beside the anchors. The vertical
offset can be weakly constrained by the anchor layout.

Accuracy is bounded by iris detection: occluded, hallucinated, or strongly
eccentric irises make estimates unavailable or unreliable. The comparison
covers eligible frames, and on broader frame selections the ranking against
EEM changes (supplementary material). Transfer of a fitted offset to another
recording is shown only qualitatively (Sec.~\ref{sec:exp:natural}), and the
refinement yields smaller gains on GazeEval than on AVA-256 ($0.15$\textdegree{}
versus $1.02$\textdegree{}). With mean errors of $5$--$9$\textdegree{},
FOCUS targets retrospective annotation, not eye-tracker-level measurement.
In future work, mutual-gaze fixations on other participants could further
constrain the offset, and applying FOCUS to the corpora of
Sec.~\ref{sec:related} would provide per-eye gaze labels at scale.

\section{Conclusion}
\label{sec:conclusion}

FOCUS estimates per-eye gaze from existing multi-view recordings without
target-based calibration of the recorded subject. On eligible reference frames with shared output support, FOCUS has the
lowest mean error among the non-oracle methods in Table~\ref{tab:main},
including a target-calibrated eyeball model, and the refinement improves two rigs that
contributed no gaze labels to training. Calibrated geometry with headset-pretrained
refinement offers a practical route to retrospective per-eye gaze annotation.

\section*{LLM Usage Statement}
Under the authors' direction, the LLM coding assistants Claude Code
(Anthropic), Codex (OpenAI), and Muse Code edited the text, wrote analysis,
evaluation, and figure scripts, and ran and summarized experiments. The
authors designed the method and experiments, checked every reported number
against its source, and take full responsibility for the content.

{
  \small
  \bibliographystyle{ieeenat_fullname}
  \bibliography{main}
}

\clearpage
\appendix
\renewcommand{\topfraction}{0.9}
\renewcommand{\bottomfraction}{0.8}
\renewcommand{\textfraction}{0.07}
\renewcommand{\floatpagefraction}{0.85}
\setcounter{topnumber}{4}
\setcounter{bottomnumber}{2}
\setcounter{totalnumber}{6}
\paragraph{Notation.}
This supplement uses the method names of the main paper. \emph{Raw optical}
gaze uses the uncorrected iris-plane normals, the \emph{fixed prior} applies
$\boldsymbol{\kappa}=(5^\circ,1.5^\circ)$, \emph{soft kappa} fits the offset
to the fixation anchors of each capture, and \emph{FOCUS} adds the learned
refinement to soft kappa. The baselines are L2CS, the pretrained GaT--Gaze360
and GaT--ST-WSGE~\cite{vuillecard2025gat} with shared training-only offsets in
the main comparison, and the target-calibrated eyeball model (EEM) released
with AVA-256. GaT zero-shot controls are labeled separately. A paired comparison between a first and a
second method is written as $\Delta$ $[a,b]$, $k$ of $N$. $\Delta$ is the
mean over subjects (captures on GazeEval and ETH-XGaze) of the difference in
mean error, first minus second, on the frames where both methods return an
estimate. $[a,b]$ is its $95\%$ interval from $10{,}000$ bootstrap resamples
of whole subjects or captures, and $k$ of $N$ counts the subjects or captures
for which the first method has the lower error. A negative $\Delta$ favors
the first method, and an interval that excludes zero marks a significant
difference.

\paragraph{Participants and consent.}
\label{sec:suppl:consent}
All participants in GazeEval and in the conversation of Fig.~1 of the main
paper took part voluntarily under our institution's internal review process
and signed a written research-participation agreement before recording. The
agreement lists the data collected, including video and 3D captures of the
face, eyes, and body and recordings of eye and gaze movements, and states
that participation can be stopped at any time without penalty. Participants
consented to the use of the recordings in research and to their disclosure
in presentations and publications, including public datasets. Their names and
contact details are withheld, while their images may be shown, as in the
figures and videos of this paper. AVA-256, ETH-XGaze, and Embody 3D are
public datasets used under their licenses.

\section{Implementation details}
\label{sec:suppl:details}

\paragraph{Triangulation.}
Each landmark is triangulated from the views in which its confidence exceeds
$0.3$, and at least two views are required. Each of $100$ RANSAC hypotheses
triangulates the landmark linearly from a random pair of views, and a view is
an inlier if its back-projected ray passes within $10$\,mm of the hypothesis.
The hypothesis with the most inliers, with ties broken by the smallest summed
ray distance, is refined by $10$ iterations of confidence-weighted,
iteratively reweighted linear least squares over its inlier views, in which
the weight of each view decays exponentially with its reprojection error. The
result is the 3D landmark, the number of supporting views, and a per-view
inlier mask.

\paragraph{Iris plane and blinks.}
The iris-plane normal is fitted by exhaustive RANSAC over every valid
three-point subset of the eight border points, at most $\binom{8}{3}=56$
hypotheses, with a $0.5$\,mm inlier threshold and at least four inliers,
followed by an SVD refit to the winning set. Blinks are detected from
eyelid-keypoint aspect ratios. Runs below the full-blink threshold that last
longer than $15$ frames are treated as tracking failures rather than blinks.
The binocular check accepts a
frame when the angle between the two visual axes is at most $20$\textdegree{}
and otherwise rejects it. The threshold lies
above the convergence of any target in our rigs and well below the
$60$--$105$\textdegree{} disagreement of an occluded eye. The binocular angle is computed without gaze labels. Evaluated against
ground-truth-defined soft-kappa errors above $30$\textdegree{} on the
$126$ AVA-256 test subjects, it attains an AUC of $0.93$.

\begin{figure}[!t]
  \centering
  \includegraphics[width=0.95\textwidth]{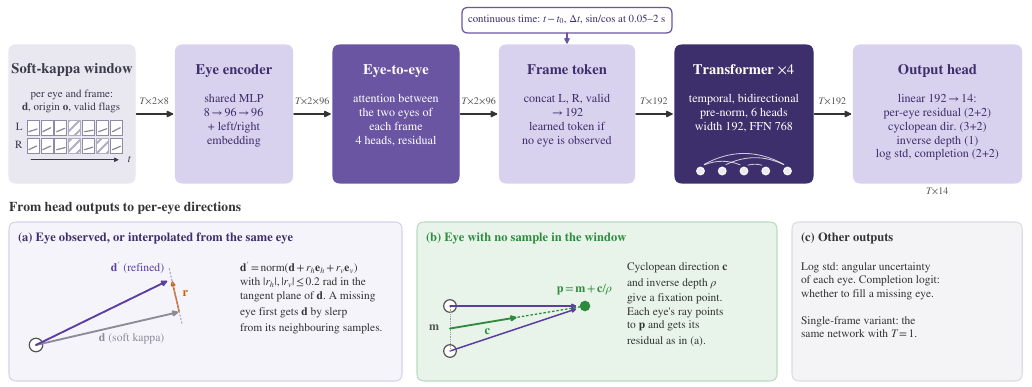}
  \caption{Refinement network. Shared eye MLPs, cross-eye attention,
  continuous-time encoding and a bidirectional transformer produce $14$
  outputs per frame from soft-kappa rays, eye origins and validity flags in
  the canonical head frame. (a)~Observed rays or rays interpolated from the
  same eye receive bounded tangent-plane rotations. (b)~Eyes unobserved
  throughout the window are completed from the predicted fixation point.}
  \Description{Block diagram of the refinement transformer: soft-kappa
  window, shared eye encoder, eye-to-eye attention, frame token with time
  encoding, four-layer temporal transformer, and output head, with insets
  showing how the head outputs become per-eye directions.}
  \label{fig:suppl:arch}
\end{figure}

\paragraph{Refinement model.}
Figure~\ref{fig:suppl:arch} shows the architecture. The forward axis of the canonical head frame is a head-fixed direction made
perpendicular to the interocular axis: the direction from the inner eye
corners to the nose tip on GazeEval, the normal to the glabella-to-nose-tip
direction and the interocular axis on ETH-XGaze, whose eye corners are not
triangulated, the tracked head pose on AVA-256, and the headset forward axis
in VR. Pitch is re-zeroed per capture so that the median
elevation of the input soft-kappa directions is zero, which uses no labels. The
transformer uses continuous-time encoding, and its output head predicts a
cyclopean direction, inverse depth, per-eye residual directions, angular
uncertainty, and completion logits, so observed rays are refined and missing
ones can be filled. The reported model receives no
quality features: its only inputs are the soft-kappa directions, their
validity, eye positions, and timestamps.

GazeBaseVR is resampled by timestamp to $30$, $60$, and $90$\,Hz. Gap,
drift, jitter, outlier, and gain parameters are measured from soft-kappa
output against ground truth on the AVA-256 training subjects. Blink durations
and the eyelid-dependent jitter of the optical axis are measured without any
gaze label from non-target segments (gaze sweeps, head-locked fixation,
expressions). Each pretraining
window is rotated randomly ($5$\textdegree{} standard deviation in yaw and
pitch, $2$\textdegree{} in roll) to absorb differences between headset and
face-derived forward axes, and the model is supervised on both hidden and
corrupted-but-observed frames. Fine-tuning uses windows at the native
$90$\,Hz and subsampled to $30$\,Hz, $36$ subjects for fitting and four
further training subjects for checkpoint selection, a learning rate of
$3\times10^{-5}$, batch size $16$, and $2{,}000$ steps, and the selected
checkpoint is step $250$.

\section{Evaluation protocol}
\label{sec:suppl:protocol}

\paragraph{Pretrained GaT adaptation.}
We use the released GaT--Gaze360 and GaT--ST-WSGE checkpoints without
network fine-tuning~\cite{vuillecard2025gat}. Both run Swin3D-T in image mode with
ImageNet RGB normalization. On AVA-256 and GazeEval, calibrated $216$\,mm
head crops are resized to $224\times224$ pixels. Predictions are lifted from
Gaze360's eye-ray coordinates to the world frame, using camera image vertical
as the roll reference. ETH-XGaze uses its normalized face patches and inverse
normalization instead. Unit directions from up to eight ranked views are
fused by a normalized unweighted mean. Each single predicted direction is
scored against both eye-specific target directions, not inferred separately
per eye.

\paragraph{Training-only GaT offset.}
For the main comparison, one head-frame yaw/pitch correction per GaT
variant is fitted using only the same $36$ AVA-256 subjects used to fit
the FOCUS refinement. The pretrained networks and view fusion are frozen.
We deduplicate overlapping training windows and uniformly sample up to
$128$ reliable frames per subject, requiring the existing $50$--$80$\,mm
eye-separation plausibility range for crop geometry. The $4{,}608$ sampled
frames provide $4{,}570$ finite fused predictions per variant
($122$--$128$ per subject). All $36$ subjects remain in fitting.
Powell optimization minimizes the mean of subject means of two-eye
angular error, with offsets bounded to $\pm45$\textdegree{} and a
zero-offset candidate assessed using training error only. GaT--Gaze360
learns yaw/pitch offsets $(0.84^\circ,0.07^\circ)$ and GaT--ST-WSGE
learns $(0.77^\circ,-3.64^\circ)$. Each pair is frozen before evaluation
and applied unchanged to every subject and rig. No checkpoint-selection,
validation, or evaluation labels enter this fit. This uses the same
fitting-subject cohort as FOCUS, not network fine-tuning or the same
number of label exposures.

\begin{table}[t]
  \centering
  \compacttable
  \setlength{\tabcolsep}{4pt}
  \begin{tabular}{lccc}
    \toprule
    Method & AVA-256 & GazeEval & ETH-XGaze \\
    \midrule
    GaT--Gaze360, zero-shot & 11.19 / 7.81 & 6.82 / 6.43 & 15.48 / 14.67 \\
    \quad + training offset & 11.15 / 7.73 & 6.64 / 6.10 & 15.55 / 14.86 \\
    GaT--ST-WSGE, zero-shot & 10.84 / 8.95 & 5.33 / 4.79 & 9.59 / 8.44 \\
    \quad + training offset & 11.66 / 8.93 & 7.73 / 8.20 & 8.60 / 7.57 \\
    \midrule
    FOCUS & \textbf{8.70 / 5.47} & \textbf{4.99 / 3.33} & \textbf{8.25 / 6.82} \\
    \bottomrule
  \end{tabular}
  \caption{GaT with and without one shared offset per model fitted on $36$
  AVA-256 training subjects, on main-paper Table~1 frames. Errors: mean of subject
  means / median of subject medians (degrees). Bold: lower error, not
  statistical significance.}
  \label{tab:gat-train-offset}
\end{table}

The correction improves GaT--Gaze360 slightly on AVA-256 and GazeEval,
and improves ST-WSGE on ETH-XGaze, but worsens ST-WSGE on AVA-256 and
GazeEval. The zero-shot rows are retained because a training-cohort
population bias does not provide a uniformly stronger baseline. These
results preserve main-paper Table~1's conditional support. They do not independently
validate its angular-change selection as true target-switch timing or
independent eye-state eligibility.

The training-corrected GaT models and FOCUS use the same AVA-256 fitting
cohort and are evaluated on identical frames, although their adaptation
capacity and label exposure differ. FOCUS has lower measured mean and
median errors than both GaT variants, with and without offsets, on all
three datasets (Table~\ref{tab:gat-train-offset}). The paired comparisons
do not establish a significant advantage over every training-corrected
baseline (Table~\ref{tab:paired}).

\paragraph{Frame sets.}
The main-paper comparison applies the reference-validity and temporal-selection
rules described in Sec.~4.2 of the main paper, then retains frames or groups
with finite outputs from all compared methods. Its eligible/reference sets contain $178{,}752$ AVA-256 frames,
$21{,}293$ GazeEval frames and $4{,}820$ ETH-XGaze groups. The shared
sets are $154{,}531$, $21{,}293$ and $4{,}820$, respectively. Both
main-paper tables, its eccentricity figure, and Tables~\ref{tab:paired},
\ref{tab:kappa-oracle}, and~\ref{tab:eccentricity} use these shared keys.
Predictions are scored before the optional annotation-quality rejection.

On AVA-256, $277{,}286$ of $285{,}375$ test-segment frames have valid
targets and $259{,}187$ have bilateral iris geometry. The archived mask
excludes $0.3$\,s after changes larger than $2$\textdegree{} in
cyclopean eye-relative target direction within a segment. Head motion and
gaps in the saved samples can change that direction at an unchanged target.

For a separate quality-filtered comparison, we retain $210{,}530$
\emph{binocular-valid} AVA-256 target frames, of which $160{,}816$ pass the
angular-change mask. Applying the same quality filter to the primary
method intersection retains $150{,}361$ AVA-256 frames and gives FOCUS
$7.46 / 5.34$\textdegree{}, versus $8.70 / 5.47$\textdegree{} on the
primary set. GazeEval is unchanged. ETH-XGaze retains $4{,}793$
quality-selected groups with FOCUS $8.19 / 6.81$\textdegree{}, versus
$8.25 / 6.82$\textdegree{} on all $4{,}820$ reference-scored groups.
These are selection-sensitivity controls, not new model fits.

The diagnostic \emph{common-output} set contains $232{,}082$ target frames
with finite outputs from the six non-GaT methods, and \emph{matched} is its
$198{,}802$ binocular-valid subset. The \emph{settled} and \emph{reliable}
sets contain $165{,}708$ and $129{,}364$ frames, respectively. They use the
fixed-prior, EEM, soft-kappa and FOCUS support, with the angular-change mask
and, for reliable frames, a further $45$\textdegree{} head-relative target
limit. They are not strict subsets of the six-method common-output set.
Table~\ref{tab:frames}(a) retains these supports. Panel~(b) compares GaT with
FOCUS on the GaT-covered subsets, using identical frames within each row.
Its settled subset is the primary AVA-256 shared set.

GazeEval's reference mask retains $21{,}293$ labeled frames from
$36{,}409$ source frames after central-segment trimming and the archived
validity rules. All listed methods return estimates on that preselected
support, and no within-segment angular change exceeds $2$\textdegree{}.
Thus $100\%$ coverage is conditional on those frames, not the full
recordings. The mask does not test transitions between separately
annotated segments or establish independent eye-state eligibility.
ETH-XGaze retains $4{,}820$ reference-scored groups from
$6{,}400$ sampled groups. This reference scope, not the
inter-eye quality flag, bounds the primary evaluated set.

\paragraph{Output coverage.}
Table~\ref{tab:coverage} reports annotation-policy coverage with quality
rejection, using the $160{,}816$ frames that pass binocular validity and the
angular-change mask as its eligible set. It is distinct from the pre-quality-selection availability in
main-paper Table~1. Under that annotation policy, raw, fixed, soft kappa and FOCUS have
the same coverage. On the recorded squint/blink/wink activity segments,
FOCUS covers $72.1\%$, EEM $81.1\%$ and L2CS $96.7\%$. Elsewhere
the figures are $97.5\%$, $98.4\%$ and $99.6\%$. These segment labels
are capture activities, not independently verified per-frame eye states.

\begin{table}[!htb]
  \centering
  \compacttable
  \setlength{\tabcolsep}{3pt}
  \adjustbox{max width=\linewidth}{%
  \begin{tabular}{lcccc}
    \toprule
    & & \multicolumn{3}{c}{All target frames} \\
    \cmidrule(lr){3-5}
    Method & Filtered eligible & All & Squint, blink, wink & Other \\
    \midrule
    Raw, fixed, soft $\kappa$, FOCUS & \textbf{100.0} & 75.9 & 72.1 & 97.5 \\
    L2CS & 98.8 & \textbf{97.1} & \textbf{96.7} & \textbf{99.6} \\
    GaT (both variants) & 96.2 & 85.2 & -- & -- \\
    EEM & 96.1 & 83.7 & 81.1 & 98.4 \\
    \bottomrule
  \end{tabular}}
  \caption{Archived AVA-256 annotation-policy coverage (\%) over $160{,}816$
  quality-selected eligible frames or all $277{,}286$ target frames and their
  activity subsets. This is not main-paper Table~1 availability.}
  \Description{Output coverage of each method on AVA-256 by frame set and
  segment type.}
  \label{tab:coverage}
\end{table}

\section{Results on other frame sets}
\label{sec:suppl:native}
\label{sec:suppl:frames}

\begin{table}[!t]
  \centering
  \compacttable
  \setlength{\tabcolsep}{4pt}
  \begin{tabular}{lrcccccc}
    \toprule
    \multicolumn{8}{l}{\textbf{(a) Full diagnostic selections}} \\
    Frames & $N$ & Raw & Fixed prior & L2CS & EEM & Soft $\kappa$ & FOCUS \\
    \midrule
    Matched & 198{,}802 & 10.84 / 8.40 & 9.59 / 7.10 & 16.38 / 13.90 & 10.44 / 8.20 & 9.93 / 7.39 & \textbf{8.96 / 6.06} \\
    Common output & 232{,}082 & 16.66 / 9.35 & 15.91 / 8.50 & 17.33 / 14.95 & \textbf{11.82} / 9.29 & 16.27 / 8.65 & 14.96 / \textbf{7.42} \\
    Settled & 165{,}708 & -- & 11.53 / 6.74 & -- & \textbf{10.35} / 7.79 & 11.96 / 6.98 & 10.88 / \textbf{5.92} \\
    Reliable & 129{,}364 & -- & 7.08 / 5.61 & -- & 8.27 / 7.04 & 7.40 / 5.70 & \textbf{6.59 / 4.70} \\
    \bottomrule
  \end{tabular}
  \par\medskip
  \begin{tabular}{lrccc}
    \toprule
    \multicolumn{5}{l}{\textbf{(b) GaT-covered subsets: same-frame comparison}} \\
    Frames & $N$ & GaT--Gaze360 & GaT--ST-WSGE & FOCUS \\
    \midrule
    Matched & 191{,}058 & 11.89 / 8.87 & 12.41 / 9.76 & \textbf{8.50 / 5.87} \\
    Common output & 206{,}828 & 12.94 / 9.53 & 13.56 / 10.45 & \textbf{11.64 / 6.31} \\
    Settled & 154{,}531 & 11.15 / 7.73 & 11.66 / 8.93 & \textbf{8.70 / 5.47} \\
    Reliable & 128{,}644 & 8.78 / 7.06 & 9.25 / 8.04 & \textbf{6.52 / 4.68} \\
    \bottomrule
  \end{tabular}
  \caption{AVA-256 errors (mean of subject means / median of subject medians,
  degrees, $126$ subjects in every row). (a)~Full diagnostic selections
  (Sec.~\ref{sec:suppl:protocol}). (b)~Available GaT predictions with the frozen
  training-only offsets and FOCUS rescored on the same frames. Missing GaT
  outputs are not imputed. The settled subset in (b) is main-paper Table~1's
  AVA-256 support. Bold: minima within each row and panel, not statistical
  significance.}
  \Description{Original diagnostic results and a separate GaT--FOCUS
  comparison with explicit, shared frame counts for the available GaT outputs.}
  \label{tab:frames}
\end{table}

Table~\ref{tab:native} reports the archived native-support diagnostic
on binocular-valid frames, without the temporal exclusion
or shared-output intersection. GazeEval retains the same reference support,
but ETH uses $4{,}793$ quality-selected groups rather than
the primary $4{,}820$. Its columns are not relabeled as main-paper Table~1 results. The GaT rows here retain
zero-shot predictions, without the training offset used in the main table.
Table~\ref{tab:frames}(a) retains the full matched, common-output, settled
and reliable diagnostic selections. Panel~(b) adds the available
training-corrected GaT predictions, with FOCUS evaluated on those same
frames. No model or training offset is refitted for these selections.

On the full diagnostic selections, FOCUS has the lowest median in every
row and the lowest mean on matched and reliable frames. EEM has the lowest
mean on common-output and settled frames. On each GaT-covered subset,
FOCUS has lower measured mean and median errors than both GaT variants.
GaT's missing outputs reflect crop-geometry and view-selection exclusions.
Its error on those unscored frames is unknown, so the GaT comparison is
conditional on the coverage shown in panel~(b). Native-support results in
Table~\ref{tab:native} use method-specific frame sets and zero-shot GaT, so
they are not directly comparable as paired results. The angular-change mask
and activity labels do not independently establish target-event timing or
per-frame eye closure.

\begin{table}[!htb]
  \centering
  \compacttable
  \setlength{\tabcolsep}{3pt}
  \adjustbox{max width=\linewidth}{%
  \begin{tabular}{lccc}
    \toprule
    Method & AVA-256 & GazeEval & ETH-XGaze \\
    \midrule
    Raw optical & 11.51 / 8.53 & 8.41 / 8.01 & 11.42 / 10.33 \\
    Fixed prior & 10.29 / 7.27 & 6.27 / 5.50 & 11.11 / 9.84 \\
    L2CS & 16.92 / 14.24 & 10.34 / 11.05 & 9.77 / 7.91 \\
    GaT--Gaze360 & 12.41 / 9.12 & 6.82 / 6.43 & 15.48 / 14.69 \\
    GaT--ST-WSGE & 12.15 / 10.17 & 5.33 / 4.79 & 9.57 / 8.44 \\
    EEM & 10.44 / 8.21 & --- & --- \\
    Soft $\kappa$ & 10.63 / 7.60 & 5.14 / 3.56 & 9.39 / 8.35 \\
    FOCUS & \textbf{9.64 / 6.27} & \textbf{4.99 / 3.33} & \textbf{8.19 / 6.81} \\
    \bottomrule
  \end{tabular}}
  \caption{Archived native-support errors (mean / median, degrees), not
  main-paper Table~1: each method is scored on its available binocular-valid frames.
  GaT is zero-shot (no training offsets). Bold: column minima.}
  \Description{Native-support angular errors of all methods on three
  datasets.}
  \label{tab:native}
\end{table}

\section{Paired comparisons}
\label{sec:suppl:paired}

\begin{table}[!t]
  \centering
  \compacttable
  \setlength{\tabcolsep}{2.4pt}
  \begin{tabular}{lcccccc}
    \toprule
    & \multicolumn{2}{c}{AVA-256 ($126$)}
    & \multicolumn{2}{c}{GazeEval ($10$)}
    & \multicolumn{2}{c}{ETH-XGaze ($80$)} \\
    \cmidrule(lr){2-3} \cmidrule(lr){4-5} \cmidrule(lr){6-7}
    Contrast & $\Delta$ [95\% CI] & Better & $\Delta$ [95\% CI] & Better
             & $\Delta$ [95\% CI] & Better \\
    \midrule
    Soft $\kappa$ $-$ raw
      & $-0.95$ $[-1.18,-0.72]$ & 91
      & $-3.28$ $[-4.03,-2.62]$ & 10
      & $-2.02$ $[-2.27,-1.77]$ & 76 \\
    Soft $\kappa$ $-$ fixed prior
      & $+0.44$ $[+0.23,+0.65]$ & 50
      & $-1.14$ $[-1.87,-0.48]$ & 8
      & $-1.72$ $[-1.94,-1.49]$ & 75 \\
    Soft $\kappa$ $-$ L2CS
      & $-5.88$ $[-6.79,-5.05]$ & 117
      & $-5.20$ $[-7.56,-2.60]$ & 9
      & $-0.40$ $[-1.03,+0.20]$ & 42 \\
    Soft $\kappa$ $-$ EEM
      & $-0.05$ $[-0.44,+0.35]$ & 68
      & --- & ---
      & --- & --- \\
    Soft $\kappa$ $-$ GaT--Gaze360
      & $-1.43$ $[-2.05,-0.79]$ & 88
      & $-1.50$ $[-3.31,+0.41]$ & 7
      & $-6.11$ $[-7.10,-5.14]$ & 76 \\
    Soft $\kappa$ $-$ GaT--ST-WSGE
      & $-1.95$ $[-2.50,-1.39]$ & 98
      & $-2.59$ $[-4.73,-0.13]$ & 8
      & $+0.84$ $[+0.34,+1.34]$ & 23 \\
    \midrule
    FOCUS $-$ soft $\kappa$
      & $-1.02$ $[-1.10,-0.94]$ & 124
      & $-0.15$ $[-0.26,-0.05]$ & 8
      & $-1.19$ $[-1.25,-1.13]$ & 79 \\
    FOCUS $-$ raw
      & $-1.97$ $[-2.23,-1.72]$ & 115
      & $-3.42$ $[-4.15,-2.79]$ & 10
      & $-3.22$ $[-3.45,-2.98]$ & 80 \\
    FOCUS $-$ fixed prior
      & $-0.58$ $[-0.81,-0.35]$ & 90
      & $-1.28$ $[-2.05,-0.58]$ & 8
      & $-2.91$ $[-3.15,-2.67]$ & 80 \\
    FOCUS $-$ L2CS
      & $-6.90$ $[-7.82,-6.05]$ & 118
      & $-5.35$ $[-7.64,-2.82]$ & 9
      & $-1.60$ $[-2.22,-1.00]$ & 60 \\
    FOCUS $-$ EEM
      & $-1.07$ $[-1.48,-0.64]$ & 91
      & --- & ---
      & --- & --- \\
    FOCUS $-$ GaT--Gaze360
      & $-2.45$ $[-3.09,-1.79]$ & 95
      & $-1.65$ $[-3.40,+0.17]$ & 8
      & $-7.31$ $[-8.28,-6.35]$ & 78 \\
    FOCUS $-$ GaT--ST-WSGE
      & $-2.97$ $[-3.53,-2.39]$ & 104
      & $-2.74$ $[-4.80,-0.37]$ & 8
      & $-0.35$ $[-0.84,+0.13]$ & 47 \\
    \bottomrule
  \end{tabular}
  \caption{Paired mean-error differences (degrees, first minus second) and
  $95\%$ whole-subject/capture bootstrap intervals on main-paper Table~1 frames. Better:
  subjects/captures with lower error. GaT includes training offsets
  (zero-shot: Table~\ref{tab:gat-train-offset}). ETH-XGaze FOCUS uses
  single-frame refinement.}
  \label{tab:paired}
\end{table}

Table~\ref{tab:paired} gives the paired comparisons on the shared frames of
Table~1 of the main paper. Differences are computed before rounding: on
ETH-XGaze, the soft-kappa and FOCUS means are $9.440403$\textdegree{} and
$8.246162$\textdegree{}, giving a $1.194240$\textdegree{} gain, reported as
$1.19$\textdegree{}. Paired comparisons are calculated before rounding
the component means. FOCUS improves on the fixed prior and EEM on
AVA-256. Its difference from train-corrected GaT--Gaze360 on GazeEval
and from train-corrected GaT--ST-WSGE on ETH-XGaze has an interval containing
zero, so a significant advantage is not established in those comparisons.

\section{Target-supervised constant-kappa reference}
\label{sec:suppl:kappa-oracle}

We compare target-free soft kappa with a \emph{target-supervised constant-kappa
oracle} on the shared frames of main-paper Table~1. Both use the same raw
rays and signed tangent-frame transformation, without learned refinement.
The oracle fits one horizontal/vertical pair per subject, shared by both
eyes. We exhaustively search $\kappa_h\in[0,15]$\textdegree{} and
$\kappa_v\in[-3,3]$\textdegree{} in $0.25$\textdegree{} steps, minimizing
mean two-eye angular error to the known targets over all scored frames.
Soft kappa instead uses latent anchor candidates and a stable-run loss,
without target assignments. Both methods are scored on the same frames,
selected before the oracle is fitted.

\begin{table}[!t]
  \centering
  \compacttable
  \setlength{\tabcolsep}{5pt}
  \begin{tabular}{lrrc}
    \toprule
    Dataset & Soft $\kappa$ & GT $\kappa$ oracle
      & Soft $-$ oracle [95\% CI] \\
    \midrule
    AVA-256 ($126$) & 9.72 & 8.68
      & $1.04$ $[0.85,1.23]$ \\
    GazeEval ($10$) & 5.14 & 4.81
      & $0.32$ $[0.11,0.57]$ \\
    ETH-XGaze ($80$) & 9.44 & 8.79
      & $0.65$ $[0.50,0.83]$ \\
    \bottomrule
  \end{tabular}
  \caption{Subject-averaged angular error (degrees) on main-paper Table~1 frames. The
  bounded constant-kappa oracle fits and scores the same targets: an
  in-sample reference, not held-out accuracy or a refinement ceiling.
  Positive soft-minus-oracle gaps favor the oracle. The $95\%$ intervals use
  $10{,}000$ paired whole-subject bootstrap resamples.}
  \Description{Matched soft-kappa and target-supervised oracle angular errors,
  with paired intervals for their difference on three datasets.}
  \label{tab:kappa-oracle}
\end{table}

Table~\ref{tab:kappa-oracle} reports the remaining gap from soft kappa to
this bounded target-supervised reference. The oracle lowers mean error
relative to soft kappa for $122$ of $126$ AVA-256 subjects (four ties), all ten GazeEval
captures, and all $80$ ETH-XGaze subjects. It is deliberately optimistic:
it uses the evaluation targets, does not establish held-out accuracy, and
neither estimates anatomical kappa nor bounds what a time-varying learned
refiner can achieve.

\section{Kappa fitted on uncued gaze}
\label{sec:suppl:heldout}

The main results fit kappa on every gaze segment of a GazeEval capture,
including the target segments that are later scored. Besides the camera and
tag fixations, each capture contains A-pose and neutral-expression
calibration ($5$\,s each), cued alternation between interior tags (near--far
and left--right, $20$\,s each), fixation of an interior tag with the head
turned or tilted ($5$\,s each), voluntary blinking ($10$\,s), and free
viewing ($30$\,s, ``look around freely''). Only blinking and free viewing
carry no gaze instruction. We refit kappa on four subsets and score the
target segments with the same frames as Table~1 of the main paper
(Table~\ref{tab:heldout}): every unscored segment, the two uncued segments,
free viewing alone, and the tag alternation and head-pose segments, in which
every fixation lies on an interior tag and none on an anchor.

Uncued-gaze fitting gives no detected mean-error change ($0.00$\textdegree{}
$[-0.14, +0.19]$ against the full fit), and the horizontal offset stays
within $0.5$\textdegree{} of the full fit for nine of the ten subjects. Free
viewing alone gives only $5$ to $13$ fixation runs per subject and raises
the error by $0.95$\textdegree{} $[0.03, 1.95]$. Fitting only on fixations of
interior tags raises it by $0.66$\textdegree{} $[0.15, 1.42]$, still below
the fixed prior ($6.27$\textdegree{}), so fixations beside the anchors cost
little. During free viewing, the visual axes fitted on uncued gaze pass
within $5$\textdegree{} of a camera in $71\%$ of frames and within
$10$\textdegree{} in $98\%$ (median $3.5$\textdegree{}). Directions drawn
uniformly within $60$\textdegree{} of the head direction of the same frames
do so in $26\%$ and $52\%$ (median $9.7$\textdegree{}), and cued camera and
tag fixations in $83\%$ and $36\%$. A calibrated rig thus supplies anchors
without instruction.

\begin{table}[!htb]
  \centering
  \compacttable
  \setlength{\tabcolsep}{2.5pt}
  \adjustbox{max width=\linewidth}{%
  \begin{tabular}{lcccc}
    \toprule
    Fit on & Late camera pass & Tags & All targets & $\kappa_h$ \\
    \midrule
    All segments & 4.56 / 2.59 & 7.00 / 4.50 & 5.14 / 3.56 & -- \\
    Unscored segments & 4.85 / 3.09 & 7.28 / 4.97 & 5.43 / 3.70 & 9 \\
    Uncued gaze & 4.66 / 2.92 & \textbf{6.68} / 4.56 & \textbf{5.14} / 3.63 & 9 \\
    Free viewing & 5.56 / 4.10 & 7.85 / 5.01 & 6.09 / 4.30 & 6 \\
    Tag fixations & 5.26 / 4.00 & 7.54 / 5.13 & 5.79 / 4.10 & 5 \\
    \bottomrule
  \end{tabular}}
  \caption{GazeEval soft-kappa errors (mean of capture means / median of
  capture medians, degrees) by fitting segments. All but the first row
  exclude scored segments. $\kappa_h$ counts captures (of $10$) within
  $0.5$\textdegree{} of the full-fit horizontal offset.}
  \Description{Soft-kappa error on GazeEval target segments for kappa fitted
  on all segments, unscored segments, uncued gaze, free viewing, and tag
  fixations.}
  \label{tab:heldout}
\end{table}

\section{Sensitivity of the kappa fit}
\label{sec:suppl:sensitivity}

Table~\ref{tab:sensitivity} varies one setting of the kappa fit at a time on
the $10$ AVA-256 validation subjects, with errors aggregated as median within
each segment and then over segments and subjects. The softmin temperature has
almost no effect between $0.1$\textdegree{} and $2$\textdegree{}, so the fit
behaves like a hard assignment to the best candidate. Candidate cones from
$15$\textdegree{} to $40$\textdegree{} give similar errors, whereas a $10$\textdegree{}
cone leaves two subjects without candidates and covers only $85\%$ of frames.
The per-run median frame loss is slightly better than the mean.

\begin{table}[!htb]
  \centering
  \compacttable
  \setlength{\tabcolsep}{2.5pt}
  \begin{tabular}{llcc}
    \toprule
    Setting & Value & Error (\textdegree{}) & Frames \\
    \midrule
    Temperature $\tau$ & $0.1$--$1.0$\textdegree{} & $8.04$ / $7.40$--$7.44$ & $100\%$ \\
                       & $2.0$\textdegree{} & $8.06$ / $7.45$ & $100\%$ \\
    \midrule
    Candidate cone & $10$\textdegree{} & $7.12$ / $7.30$ & $85\%$ \\
                   & $15$\textdegree{} & $8.38$ / $7.87$ & $100\%$ \\
                   & $20$\textdegree{} (ours) & $8.04$ / $7.40$ & $100\%$ \\
                   & $30$\textdegree{} & $8.12$ / $7.48$ & $100\%$ \\
                   & $40$\textdegree{} & $8.03$ / $7.50$ & $100\%$ \\
    \midrule
    Frame loss & median (ours) & $8.04$ / $7.40$ & $100\%$ \\
               & trimmed mean & $8.04$ / $7.39$ & $100\%$ \\
               & mean & $8.09$ / $7.58$ & $100\%$ \\
    \bottomrule
  \end{tabular}
  \caption{Soft-kappa error on the $10$ AVA-256 validation subjects (mean /
  median over subjects) when one fitting setting is changed.}
  \Description{Soft-kappa error for different softmin temperatures, candidate
  cones, and frame losses.}
  \label{tab:sensitivity}
\end{table}

\section{Robustness of the anchor assumption}
\label{sec:suppl:anchors}

We test the anchor assumption (Sec.~3.6 of the main paper) by moving camera
anchors $100$ to $400$\,mm along the enclosure in random directions or keeping
random subsets. Both tests use the equal-prior fit in Table~\ref{tab:anchors}
as their reference and score binocular-valid frames
(Sec.~\ref{sec:suppl:protocol}).

\begin{table}[!htb]
  \centering
  \compacttable
  \setlength{\tabcolsep}{2.5pt}
  \adjustbox{max width=\linewidth}{%
  \begin{tabular}{llccc}
    \toprule
    Anchors & Method & AVA-256 & GazeEval & ETH-XGaze \\
    \midrule
    Rig                & Soft $\kappa$ & 10.63 / 7.60 & 5.14 / 3.56 & 9.39 / 8.35 \\
                       & FOCUS & 9.64 / \textbf{6.27} & \textbf{4.99} / \textbf{3.33} & \textbf{8.19} / \textbf{6.81} \\
    Rig, equal prior   & Soft $\kappa$ & 10.50 / 7.65 & 5.52 / 3.68 & 9.53 / 8.38 \\
                       & FOCUS & \textbf{9.51} / 6.38 & 5.38 / 3.48 & 8.33 / 6.94 \\
    \bottomrule
  \end{tabular}}
  \caption{Candidate-prior comparison on binocular-valid targets (mean of
  subject means / median of subject medians, degrees). \emph{Rig, equal prior}
  reimplements the fit with equal candidate weights and is the reference for
  Table~\ref{tab:anchor-robustness}. FOCUS uses unchanged refiners.
  Bold: dataset minima.}
  \Description{Soft-kappa and FOCUS errors with rig anchors using the fitted
  method's candidate priors or equal candidate weights on three datasets.}
  \label{tab:anchors}
\end{table}

Moving the camera anchors changes the error little
(Table~\ref{tab:anchor-robustness}). On AVA-256, where the enclosure is about
$1$\,m away, a $400$\,mm shift corresponds to an angular displacement of about
$22$\textdegree{}. Yet the soft-kappa mean rises only from $10.50$\textdegree{}
to $10.66$\textdegree{}, and the horizontal offset moves by a median of
$0.5$\textdegree{}. Vergence provides a depth cue for the horizontal offset, and a point
beside a camera on the enclosure lies at nearly the same depth. However,
retained runs do not abstain: they still contribute candidate losses, and
systematic misses can bias the offset.

\begin{table}[!htb]
  \centering
  \compacttable
  \setlength{\tabcolsep}{3pt}
  \begin{tabular}{llcc}
    \toprule
    Anchors & Setting & AVA-256 & GazeEval \\
    \midrule
    All cameras & & 10.50 / 7.65 & 5.52 / 3.68 \\
    \midrule
    Moved & $100$\,mm & 10.55 / 7.43 & 5.45 / 3.60 \\
          & $200$\,mm & 10.69 / 7.72 & 5.68 / 3.83 \\
          & $400$\,mm & 10.66 / 7.72 & 5.68 / 3.95 \\
    \midrule
    Subset & $50\%$ & 10.50 / 7.32 & 5.64 / 3.62 \\
           & $25\%$ & 10.54 / 7.67 & 5.60 / 3.93 \\
           & $12.5\%$ & 10.56 / 7.75$^*$ & 6.66 / 5.12 \\
           & $6\%$ & 10.65 / 8.19$^*$ & 6.45 / 4.43$^*$ \\
    \bottomrule
  \end{tabular}
  \caption{Camera-anchor perturbations on binocular-valid targets
  (soft-kappa mean / median, degrees): random displacement along the
  enclosure or random subsets (three draws). $^*$Fits with fewer than three
  runs are excluded (AVA-256: $3/378$ and $75/378$, GazeEval: $3/30$).}
  \Description{Soft-kappa error when camera anchors are displaced or
  subsampled.}
  \label{tab:anchor-robustness}
\end{table}

The fit degrades when few runs have a nearby anchor. Keeping a quarter of the
cameras ($40$ on AVA-256, $24$ on GazeEval) raises the mean by at most
$0.12$\textdegree{}. With $12$ GazeEval cameras the mean rises to
$6.66$\textdegree{} and the horizontal offset moves by a median of
$1.75$\textdegree{}. With $10$ AVA-256 cameras, $75$ of $378$ fits have fewer
than three runs with a candidate and fail. A consistent offset between gaze
and anchors, such as a subject who always looks above the cameras, does not
average out and is absorbed by the vertical offset.

\section{Fixation points}
\label{sec:suppl:fixation}

The fitted fixation points are selected from the candidate anchors rather
than localized continuously. Surveyed targets are used only to score
Euclidean distance. This point-evaluation support and aggregation remain
distinct from the main angular-error table. ETH-XGaze has $4{,}820$
reference groups in both analyses, but anchor-selection errors in meters
do not measure angular error or continuous-gaze localization.

\begin{table}[!t]
  \centering
  \compacttable
  \setlength{\tabcolsep}{4pt}
  \begin{tabular}{lrrcc}
    \toprule
    Dataset & Frames & Runs & Frame summaries & Equal-run summaries \\
    \midrule
    AVA-256 ($126$) & 150{,}090 & 1{,}033
      & 0.230 / 0.267 & 0.280 / 0.298 \\
    GazeEval ($10$) & 15{,}489 & 209
      & 0.126 / 0.927 & 0.388 / 0.908 \\
    ETH-XGaze ($80$) & 4{,}820 & 1{,}071
      & 0.119 / 0.138 & 0.116 / 0.135 \\
    \bottomrule
  \end{tabular}
  \caption{Fitted anchor-selection errors (median / mean, meters), not
  main-paper Table~1 angular support. Frame summaries aggregate frames within captures.
  Equal-run summaries aggregate frames within runs, then runs within
  captures. Both aggregate captures equally, using medians for the median
  statistic and means for the mean at every level. Runs are temporal/supplied
  on AVA-256 and GazeEval, and screen-cell groups on ETH-XGaze.}
  \Description{Fitted anchor errors with frame and equal-run aggregation,
  reporting median and mean errors on three datasets.}
  \label{tab:point-baseline}
\end{table}

Table~\ref{tab:point-baseline} reports both aggregation schemes. With frame
summaries within captures, the median fitted-point error is $0.23$\,m on
AVA-256 and $0.13$\,m on GazeEval. On ETH-XGaze it is $0.12$\,m with
screen-cell/run summaries ($0.119$\,m with frame summaries and
$0.116$\,m with run summaries). Frame summaries give longer runs
more weight within a capture, whereas equal-run summaries do not.
The GazeEval mean remains high ($0.927$\,m with frame summaries),
reflecting a heavy error tail.

On the AVA-256 and GazeEval scored frames, about half of fitted
points lie within $0.25$\,m of the target, and $97\%$ and $56\%$,
respectively, lie within $0.5$\,m.

For context, the calibrated camera centers have median nearest-neighbor
spacing of about $0.12$\,m on AVA-256 (per-rig medians range
$0.119$--$0.128$\,m) and $0.66$\,m on GazeEval (interquartile range
$0.39$--$0.84$\,m). ETH-XGaze uses a $0.05$\,m screen lattice. These are
full-rig spacings, not spacings within the visibility-filtered, run-dependent
candidate sets. Fixation points are anchor-conditioned estimates, not
continuous localization of arbitrary scene objects.

\begin{figure}[!htb]
  \centering
  \includegraphics[width=0.9\columnwidth]{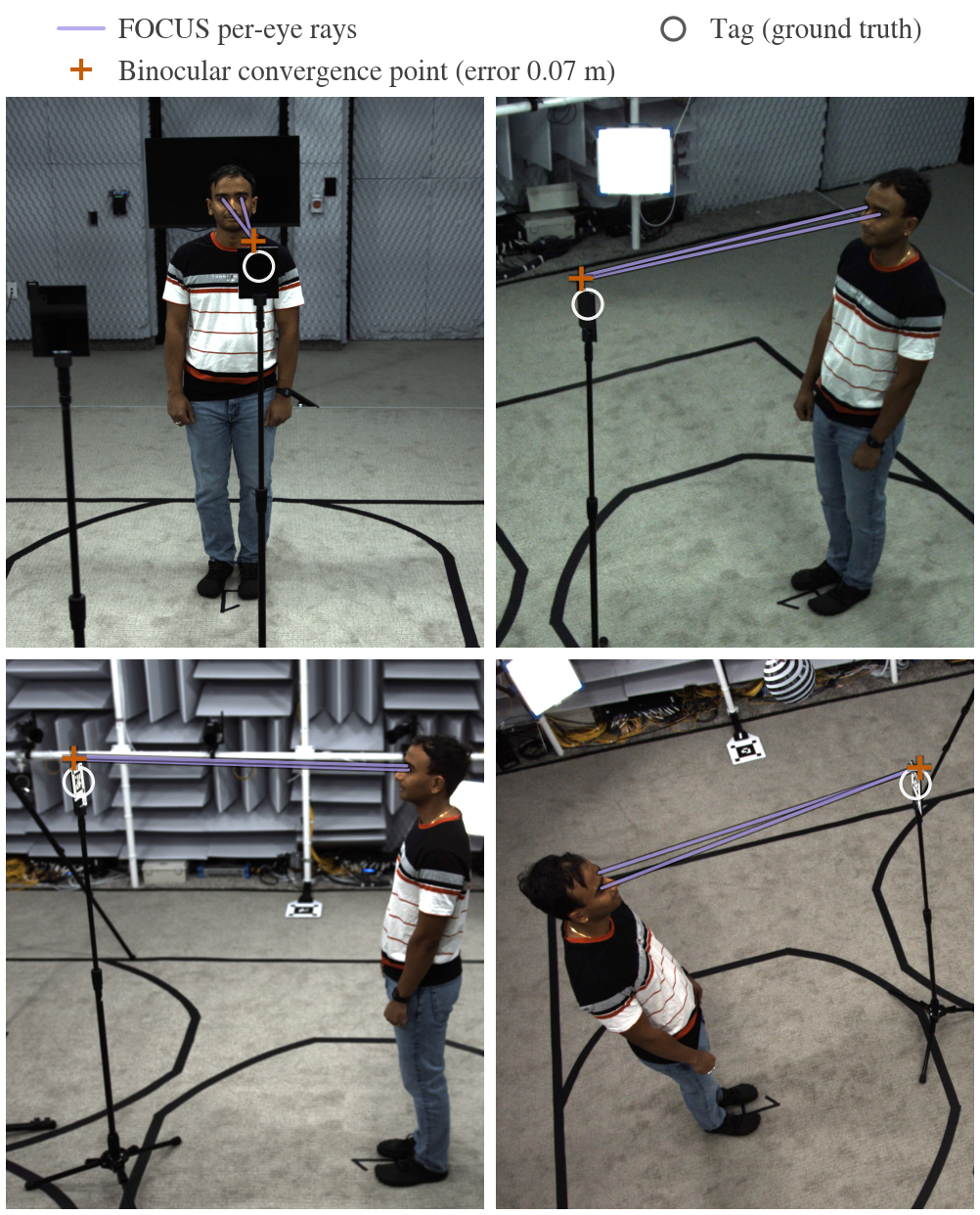}
  \caption{Four calibrated views of binocular convergence on a GazeEval
  interior tag at $1.02$\,m. Corrected ray ends are closest points to
  convergence (orange cross), $0.07$\,m from the tag (white ring).}
  \label{fig:fixation}
\end{figure}

Figure~\ref{fig:fixation} shows FOCUS on a GazeEval tag segment that is not
used in the optimization and only evaluated. Kappa is fitted on the
unscored segments (Sec.~\ref{sec:suppl:heldout}), so the fit never sees
this tag. The corrected
visual axes of the two eyes converge $0.07$\,m from the tag, at a distance of
$1.02$\,m.

\section{Refinement model on AVA-256 validation subjects}
\label{sec:exp:refinement}

We evaluate the refinement model on the $10$ frozen AVA-256 validation
subjects, none of which contributes to pretraining-noise estimation,
fine-tuning, or checkpoint selection. Errors are per eye and pooled over
eye-frames, on the reliable frames of Sec.~\ref{sec:suppl:protocol} that have
a FOCUS output and on every observed frame with a valid target.

\begin{table}[!htb]
  \centering
  \compacttable
  \setlength{\tabcolsep}{3pt}
  \adjustbox{max width=\linewidth}{%
  \begin{tabular}{lccc}
    \toprule
    & Soft $\kappa$ & + pretrained & + fine-tuned \\
    \midrule
    \multicolumn{4}{l}{\emph{Reliable frames ($25{,}049$ eye-frames)}} \\
    Median, pooled & 5.22 & 4.93 & \textbf{3.90} \\
    Mean, pooled & 6.35 & 6.10 & \textbf{5.34} \\
    90th percentile & 12.14 & 11.91 & \textbf{10.72} \\
    Median of subject medians & 5.44 & 5.06 & \textbf{3.97} \\
    Subjects improved & -- & 7 of 10 & 9 of 10 \\
    \midrule
    \multicolumn{4}{l}{\emph{All observed frames ($55{,}818$ eye-frames)}} \\
    Median, pooled & 7.87 & 7.59 & \textbf{6.70} \\
    Mean, pooled & 17.41 & 16.75 & \textbf{15.92} \\
    Median of subject medians & 7.90 & 7.66 & \textbf{6.53} \\
    Subjects improved & -- & 9 of 10 & 10 of 10 \\
    \bottomrule
  \end{tabular}}
  \caption{Refinement on $10$ AVA-256 validation subjects (degrees, pooled
  eye-frame errors unless stated). Pretrained: image-free GazeBaseVR,
  applied zero-shot. Fine-tuned: supervision on $36$ AVA-256 training
  subjects---the main paper's model.}
  \Description{Pooled and per-subject angular errors of soft kappa alone, with
  the pretrained refinement model, and with the fine-tuned refinement model on
  the AVA-256 validation subjects.}
  \label{tab:refinement}
\end{table}

Table~\ref{tab:refinement} reports the results. Applied zero-shot, the
image-free pretrained model reduces the median error on reliable frames from
$5.22$\textdegree{} to $4.93$\textdegree{}. Supervised fine-tuning reduces it
to $3.90$\textdegree{}, a $25\%$ reduction, and the median of per-subject
medians from $5.44$\textdegree{} to $3.97$\textdegree{}. The error decreases
for $9$ of the $10$ subjects and for $75\%$ of reliable eye-frames. A single
yaw and pitch offset fitted on the training subjects reaches only
$5.01$\textdegree{}, and the fine-tuning labels have each subject's constant
offset removed, so the gain is not a constant bias correction.

On $671$ deliberately hidden eye-frames, the fine-tuned model's median
of subject-median errors is $4.30$\textdegree{}. Same-eye interpolation
reaches $5.27$\textdegree{} on interpolation-supported queries. The median
across subjects of their median paired improvements is $0.72$\textdegree{}
($0.25$\textdegree{} pretrained), not the difference of the aggregate
medians. This test does not establish accuracy on naturally missing inputs.


\section{Ablations of the learned model}
\label{sec:suppl:ablation}

Table~\ref{tab:ablation-full} compares training and input variants on
$210{,}530$ quality-filtered AVA-256 frames and the GazeEval reference set,
not the primary $154{,}531$ shared AVA-256 frames. These sets are not nested.
The variants are not all one-factor controls. \emph{No VR pretraining} resets only modules with
\texttt{reset\_parameters}, leaving attention input projections and standalone
parameters pretrained. 

The fixed-prior variant also changes label-offset removal and the input
convention, so it does not isolate the need for fitted kappa. The single-frame
variant shares the training subjects, pretraining checkpoint and selection
rule with full FOCUS, but uses fewer frame tokens per batch, no temporal gap
sampling, and different ordering of reliability masking relative to cropping
and label-offset removal. Its checkpoint is step $1{,}000$, not $250$.
It therefore does not isolate the effect of temporal attention.

On the quality-filtered AVA-256 frames, windowed FOCUS improves mean error over
the single-frame model by $0.16$\textdegree{} ($[0.13,0.19]$). It is tied on the $160{,}816$ frames
passing the angular-change mask and improves by $0.66$\textdegree{}
($[0.60,0.73]$) on the $49{,}714$ excluded frames. These are mask-defined
sets, not independently verified post-switch periods.

On primary shared frames, single-frame minus windowed mean error is
$-0.02$\textdegree{} $[-0.05,+0.01]$ on AVA-256 and
$-0.01$\textdegree{} $[-0.25,+0.24]$ on GazeEval. Neither interval excludes
zero. GazeEval medians favor windowed FOCUS ($3.33$\textdegree{} versus
$3.54$\textdegree{}). Gains over soft kappa are $-0.15$\textdegree{}
$[-0.26,-0.05]$ for windowed and $-0.16$\textdegree{} $[-0.38,+0.08]$ for
single-frame FOCUS. Only the former is significant, not their direct comparison.

\begin{table}[!htb]
  \centering
  \compacttable
  \setlength{\tabcolsep}{3pt}
  \adjustbox{max width=\linewidth}{%
  \begin{tabular}{lcccc}
    \toprule
    & \multicolumn{2}{c}{AVA-256} & \multicolumn{2}{c}{GazeEval} \\
    \cmidrule(lr){2-3} \cmidrule(lr){4-5}
    Model & Error & $\Delta$ & Error & $\Delta$ \\
    \midrule
    Soft $\kappa$ & 10.63 / 7.60 & -- & 5.14 / 3.56 & -- \\
    FOCUS (full) & 9.64 / 6.27 & $-1.00$ & 4.99 / 3.33 & $\mathbf{-0.15}$ \\
    Single frames & 9.80 / 6.20 & $-0.84$ & 4.98 / 3.54 & $-0.16$ \\
    \midrule
    VR pretraining only & 10.33 / 7.22 & $-0.30$ & 5.08 / 3.50 & $-0.06$ \\
    No VR pretraining & 9.66 / 6.65 & $-0.98$ & 5.42 / 4.23 & $+0.28$ \\
    Offset removal only & 8.90 / 5.13 & $-1.73$ & 5.70 / 4.60 & $+0.56$ \\
    Rotation only & 9.01 / 5.72 & $-1.62$ & 6.57 / 5.50 & $+1.44$ \\
    Neither & 8.72 / 5.06 & $-1.91$ & 6.94 / 6.14 & $+1.80$ \\
    Fixed-prior input & 9.11 / 5.91 & $-1.53$ & 7.69 / 7.72 & $+2.55$ \\
    \bottomrule
  \end{tabular}}
  \caption{Quality-filtered ablation errors (mean / median, degrees).
  $\Delta$ is relative to soft kappa, with negative values indicating improvement.
  Comparability limits are described in the text. ``No VR pretraining''
  retains some pretrained parameters.
  GazeEval $95\%$ intervals: full model $[-0.26,-0.05]$ ($8/10$ captures
  improve), VR pretraining alone $[-0.11,-0.02]$, single-frame $[-0.38,+0.08]$.}
  \Description{Errors of ablated learned models on AVA-256 and GazeEval.}
  \label{tab:ablation-full}
\end{table}

\section{Refinement gain by gaze eccentricity}
\label{sec:suppl:eccentricity}

The main paper's eccentricity figure uses exactly its $154{,}531$ shared
AVA-256 frames. Eccentricity is the angle between the surveyed target
viewed from the eye midpoint and the tracked head-forward direction,
without prediction-dependent pitch re-zeroing. It is head-relative gaze,
not obliqueness to a particular camera. Bins are left-closed/right-open at
$0$, $15$, $30$, $45$, and $60$\textdegree{}, with the last containing
all angles at least $60$\textdegree{}. Every scored frame belongs to one
bin. None is removed based on its error.

\begin{table}[!htb]
  \centering
  \compacttable
  \setlength{\tabcolsep}{3pt}
  \begin{tabular}{lrrccc}
    \toprule
    Angle & Frames & Subjects & Soft $\kappa$ & FOCUS & Gain \\
    \midrule
    $0$--$15$ & 36{,}798 & 126 & 5.58 & 5.34 & 0.24 \\
    $15$--$30$ & 45{,}304 & 126 & 7.00 & 6.20 & 0.80 \\
    $30$--$45$ & 49{,}915 & 126 & 9.96 & 8.64 & 1.33 \\
    $45$--$60$ & 19{,}957 & 125 & 22.46 & 20.38 & 2.08 \\
    $\geq60$ & 2{,}557 & 63 & 43.94 & 41.71 & 2.24 \\
    \bottomrule
  \end{tabular}
  \caption{AVA-256 eccentricity results on main-paper Table~1 support (degrees). Errors
  are averaged within subject/bin, then equally across contributing
  subjects. Gain is soft kappa minus FOCUS, before rounding. The main
  figure shows gains with pointwise bootstrap intervals.}
  \Description{Subject-weighted soft-kappa and FOCUS errors by target
  eccentricity, with exact frame and subject counts.}
  \label{tab:eccentricity}
\end{table}

The figure's pointwise $95\%$ intervals use $10{,}000$ resamples of all
$126$ whole subjects, with the same sampled identities for every bin. Empty
subject/bin cells contribute no value. Because subject
composition changes across bins, we also compare central
($<30$\textdegree{}) and eccentric ($\geq45$\textdegree{}) gaze within
only the $125$ subjects having both. Their mean refinement gains are
$0.56$\textdegree{} and $2.15$\textdegree{}, respectively, with a paired
difference of $1.58$\textdegree{} $[1.39,1.77]$. The mean gain increases
across the reported eccentricity bins, but high-eccentricity absolute errors
remain large. This measures reduction in angular error,
not the size of the model's applied rotation or the cause of the input error.

\section{What the single-frame model uses}
\label{sec:suppl:oneeye}

Table~\ref{tab:oneeye} tests whether the single-frame model corrects each eye on
its own or uses the other eye. We run it on the archived binocular-valid target frames with both eye
inputs supplied, or with one eye input marked as unobserved. We score the
still-observed eye against its target direction and report the error change
from its soft-kappa input. Hiding one eye removes most of the gain on all three rigs.
Giving both eyes the average of their soft-kappa directions, without any
learning, changes the error by less than $0.1$\textdegree{}. The model
therefore learns a correction that compares the two eyes, rather than a fixed
per-eye correction or an average. Hidden eyes are rarer in training than
visible ones, so the one-eye rows may slightly understate what the model does
with a single eye.

\begin{table}[!htb]
  \centering
  \compacttable
  \setlength{\tabcolsep}{3pt}
  \begin{tabular}{lccc}
    \toprule
    Input & AVA-256 & GazeEval & ETH-XGaze \\
    \midrule
    Both eyes & $-0.84$ & $-0.16$ & $-1.20$ \\
    One eye & $-0.32$ & $-0.02$ & $-0.25$ \\
    Two-eye average & $-0.05$ & $-0.06$ & $+0.02$ \\
    \bottomrule
  \end{tabular}
  \caption{Mean-error change from soft kappa on binocular-valid targets
  (degrees, per eye, mean of subject means). One eye: average of left-hidden
  and right-hidden runs. Two-eye average: both rays use the mean soft-kappa
  direction, without learning. Archived supports: $210{,}530$ AVA-256,
  $21{,}293$ GazeEval, and $4{,}793$ ETH-XGaze frames/groups. Capture pitch
  re-zeroing remains fixed from the original two-eye inputs.}
  \Description{Single-frame refinement gain with both eyes, one eye, and a
  non-learned two-eye average on three rigs.}
  \label{tab:oneeye}
\end{table}

\section{Embody 3D conversations}
\label{sec:suppl:embody}

For the conversation in Fig.~1 of the main paper, $24$ and $15$ fixation
runs in the two solo segments produce offsets of $(8.5^\circ, -3.0^\circ)$
and $(8.0^\circ, -2.5^\circ)$. Figure~3 of the main paper shows FOCUS on
three further two-person conversations from Embody 3D~\cite{mclean2025embody3d},
recorded without gaze targets. Each person's kappa is fitted only on five short segments in which
that person is alone in the dome. It is then held fixed for the
conversation, where the refinement model processes every frame. A frame counts as gaze on the partner when the binocular FOCUS
direction passes within $12$\textdegree{} of the direction to the partner's
eye midpoint, after hysteresis and a $0.5$\,s median filter. For visualization,
blinks are detected from eyelid-keypoint aspect ratios: frames whose lower
ratio falls below $0.6$ of the person's median are labelled as blinks and
shown without rays. Across the three clips, each person looks at the
partner in $62$ to $100\%$ of the tracked frames, and both do so at once in
$43$ to $90\%$ of the frames.

No ground truth exists for these conversations. As an independent check, the
head yaw from the 3D eye line is within $35$\textdegree{} of the direction
to the partner on every gaze-on-partner frame. Two of eight processed
conversations could not be fitted, because one person in each had too few
stationary fixation runs in the pose segments, the limitation discussed in
Sec.~5 of the main paper. With few runs, the vertical offset often stays at
the $\pm3$\textdegree{} search bound (Sec.~3.6 of the main paper), and in some
windows the rays pass a few degrees above the partner's eyes.

\section{Runtime}
\label{sec:suppl:runtime}

Table~\ref{tab:runtime} reports the cost of each stage with one CPU thread,
except keypoint detection. After keypoint detection, triangulation dominates,
and L2CS needs an order of magnitude more time per frame than the geometric
stages of FOCUS, before face detection is counted. Keypoint detection averages
$3.9$\,s per multi-view frame on one NVIDIA A100 GPU in the evaluated setup.
It is the dominant cost of FOCUS, but runs once per recording and is shared
with the raw and fixed-prior baselines.

\begin{table}[!htb]
  \centering
  \compacttable
  \setlength{\tabcolsep}{4pt}
  \begin{tabular}{llr}
    \toprule
    Method & Stage & Time \\
    \midrule
    FOCUS & Triangulation & $\le 0.51$\,s / frame \\
          & Iris-plane fit, both eyes & $11$\,ms / frame \\
          & Fixation runs & $0.1$\,s / capture \\
          & Kappa fit & $11$--$45$\,s / capture \\
          & Refinement model & $0.3$\,ms / frame \\
    \midrule
    L2CS & ResNet-50, $8$ views & $5.4$\,s / frame \\
    \midrule
    \multicolumn{3}{l}{\emph{One NVIDIA A100 GPU}} \\
    FOCUS & Keypoint detection & $3.9$\,s / frame \\
    \bottomrule
  \end{tabular}
  \caption{Runtime uses one CPU thread above the last rule and one NVIDIA
  A100 GPU for keypoint detection below. Detection is excluded from CPU timings. Triangulation is
  a synthetic NumPy upper bound ($54$ landmarks, $30$ views). L2CS uses an
  architecture/input-matched network ($448^2$ pixels). EEM's per-subject
  target calibration makes runtime incomparable.}
  \label{tab:runtime}
\end{table}

\end{document}